\documentclass[10pt,twocolumn,letterpaper]{article}

\usepackage[pagenumbers]{cvpr} % To force page numbers, e.g. for an arXiv version

\usepackage{booktabs}
\usepackage{multirow}

\usepackage{todonotes}
\usepackage[normalem]{ulem}
\usepackage{xspace}
\usepackage{float} % for [H] figure placement
\usepackage{tabularx}
\usepackage{subcaption}
\usepackage{enumitem}

\makeatletter
\newcommand*\iftodonotes{%
  \if@todonotes@disabled
    \expandafter\@secondoftwo
  \else
    \expandafter\@firstoftwo
  \fi
}
\makeatother

\makeatletter
\renewcommand{\paragraph}{%
  \@startsection{paragraph}{4}%
  {\z@}{2ex \@plus 1ex \@minus .2ex}{-1em}%
  {\normalfont\normalsize\bfseries}%
}
\makeatother

\definecolor{cvprblue}{rgb}{0.21,0.49,0.74}
\usepackage[pagebackref,breaklinks,colorlinks,allcolors=cvprblue]{hyperref}

\def\confName{CVPR}
\def\confYear{2027}

\title{Model Soups for the Real World: \\ Merging Specialists Across Data Partitions}
\author{Gaurav Iyer \thanks{Corresponding author: gaurav.iyer@mila.quebec}\\
McGill University\\
Mila -  Quebec AI Institute\\
\and
Evan Shelhamer\\
University of British Columbia\\
Vector Institute \\
\and
David Rolnick\\
McGill University\\
Mila - Quebec AI Institute\\
}

\begin{document}
\maketitle
\begin{abstract}
For many real-world applications, foundation models are finetuned to create models that are tailored to a particular ``partition'' (\eg a region, location, or site). However, these specialists rarely generalize to other partitions. Training on data from different partitions can help, but data is often siloed due to privacy, security or ownership restrictions. Therefore, users seeking their own specialist models may only have access to other specialists, along with varying amounts of target data and training budgets. In analogous multi-task learning settings, model soups -- parameter space combinations of multiple finetuned models -- have proven successful, but existing evaluations do not consider the constraints that real-world applications pose. To this end, we design distributed-data tasks across different domains and study the usefulness of model soups when allowing for different amounts of data and training budgets. With minimal target data, greedy soups are the best option. However, greedy soups depend on specialist evaluation, which can be unreliable with limited labeled data. In this case, we show how users can use unlabeled data to improve the mixing weights of the soup without the need for any validation data. Finally, with labeled target data, soups provide a reliable starting point for adaptation across training budgets: after linear probing, they match or outperform the best specialists, and are better initializations for full finetuning compared to the original foundation model. Overall, our work shows model soups can be valuable for geographic generalization, with different promising methods of using them depending on the resources available to each user.
\end{abstract}    
\section{Introduction}
\label{sec:intro}

Foundation models are routinely finetuned for downstream tasks across computer vision \cite{he2016deep} and a wide range of applications, including remote sensing \cite{herzog2025olmoearthstablelatentimage, bountos2025fomo}, climate and Earth systems \cite{schmude2024prithviwxcfoundationmodel} and biology \cite{gu2026bioclip}. Practitioners often adapt these models to data from their
\textit{partition} of interest \eg identifying crop types in a particular region
of a country, or using medical imagery from a particular hospital. As a result,
many \textit{specialists} finetuned from the same set of foundation
models now exist, and are increasingly shared through public repositories \cite{huang2023lorahub}.

However, specialists rarely transfer well beyond the target partition they were tailored to. Such limitations have been observed, for example, in deep learning-based weather models \cite{harder2026benchmarking, harder2025rainshiftbenchmarkprecipitationdownscaling, crasto2026latentdomainmodelingimproves}. One of the most reliable strategies to improving geographic generalization is to train on geographically diverse data \cite{harder2026benchmarking} but pooling data into a single dataset can be inconvenient for many reasons: (labeled) data might be siloed due to privacy, security or ownership restrictions, and there may be severe imbalances in how computational resources, such as bandwidth and hardware accelerators are distributed.

Viewing each partition as a separate task, training on geographically diverse data can be seen as a form of multi-task learning \cite{caruana1997multitask}, except data cannot be pooled across different tasks (\ie partitions). Alternatives such as federated learning \cite{mcmahan2017communication}, ensembles and mixture-of-experts come at the cost and complexity of, respectively, synchronized communication, higher inference overheads, and a router that must be (re-)trained whenever a new model is added.

In various multi-task settings, model soups \cite{wortsman2022model} have emerged as a attractive option -- taking models that have been finetuned separately on each task and combining them in parameter-space to produce a single model that ideally performs as well or better than the source models, while costing only as much as a single model at inference time. One may therefore ask whether souping specialists could improve geographic generalization without pooling the data itself. Moreover, the main requirement of souping -- that
models share an architecture and pretrained initialization -- is naturally
satisfied when specialists are finetuned from the same foundation model.

Existing work evaluating model soups is typically far from real-world deployment settings \citep{Paleyes_2022, abdollahpoorrostam2026modelsoupsneedingredient}. Such works often evaluate on standardized image or language benchmarks \citep{yadav2023ties, yang2024adamerging, yang2026model} using standardized architectures for multi-task learning such as CLIP \citep{radford2021learning} or language models in data-free settings \citep{wortsman2022model, ilharco2022editing,
yu2024language}. The analogy between geographic generalization and multi-task learning is also imperfect -- specialists are optimized to solve the same task with the same label space, use a very different set of architectures from those used in multi-task learning setups. Therefore, it is unclear whether the success of model merging in multi-task settings would carry over to geographic generalization.

Moreover, whether and how model soups should be used depends on each user's constraints -- a user without target data or a training budget can only select a model to deploy, while a user with labeled data and compute can adapt a model to their partition. To study whether model soups are useful for geographic generalization, first \textbf{we build a realistic testbed for evaluation of model soups under geographic/location shift}, spanning different domains and tasks. We then consider the different problems faced by users with different levels of access to target data and training budgets. 

Our main findings are as follows:
\begin{enumerate}[itemsep=1.5ex]
    \item \textbf{For users with minimal data, greedy soups are the best choice.} Uniform soups are usually outperformed by the best source specialist, and often coincide with greedy soups, indicating that combining specialists without further adaptation rarely helps.
    \item \textbf{Users with access to unlabeled target data can produce better soups with minimal resources, even when specialists can't be evaluated.} We introduce entropy- and similarity-weighted mixing, showing these methods can find specialist proportions that significantly outperform uniform soups and picking specialists at random.
    \item \textbf{Users with labeled data can finetune soups to produce better target models at various training budgets.} We show that, after linear probing, soups match or outperform the best source specialist. Similarly, soups can ``replace'' the original foundation model as a better initialization for full finetuning. 
\end{enumerate}

\vspace{\baselineskip}

Taken together, our results suggest that model soups are a valuable technique for geographic generalization, but whether and how they should be used depends on the resources available to the user. In most cases, users without target data to train on are best served by evaluating and selecting a single specialist, while users with unlabeled data can use it to produce soups that are better tailored to their partition without any model training. Once labeled data is available, soups become a reliable starting point for adaptation across a range of training budgets.

\section{Related Work}
\label{sec:related_work}

\paragraph{Model Soups and Model Merging.} Averaging model parameters across different finetunings to improve performance and robustness was popularized by \citep{wortsman2022model}. The success of this approach is explained by linear mode connectivity \citep{frankle2020linear}, the observation that models finetuned from a shared pretrained model tend to lie in the same low-loss basin. This phenomenon can also be approximated in independently trained models by exploiting permutation symmetries in the parameter space \citep{ainsworth2023git}. Subsequently, a large body of work proposing more principled and sophisticated model merging techniques has emerged. Fisher-weighted averaging \citep{matena2022merging} uses the Fisher information to improve model merging for robust finetuning and model ensembling. The notion of task-vectors -- task-specific directions in parameter space -- to combine knowledge across various tasks was introduced by \cite{ilharco2022editing}, which is further built on by \cite{yadav2023ties}. Their work proposes to eliminate parameter interference across tasks by eliminating low magnitude elements and resolving sign disagreements across task vectors. RegMean \cite{jin2022dataless} produces soups by minimizing the $\ell_2$ distance between individual model predictions and the merged model. DARE \cite{yu2024language} randomly drops and rescales task-vector elements to merge different task-specific language models. These methods are almost always evaluated in a multi-task setting, where each constituent model is fine-tuned on a \emph{different} task and the goal is a single model that performs all of them, typically with CLIP-style or language backbones \cite{ilharco2022editing,yadav2023ties,yadav2024matters}. In contrast, all of our specialists solve the \emph{same} task with the same label space, use model architectures that often require the retraining of a prediction head, and differ in the partition their data comes from. The goal is then to generalize or adapt to a new partition rather than to retain several distinct capabilities.

\vspace{-5pt}
\paragraph{Learning Mixing Weights.}
AdaMerging \cite{yang2024adamerging}, in the spirit of entropy-based test time adaptation \citep{wang2021tentfullytesttimeadaptation}, learns task-wise or layer-wise mixing weights by minimizing the prediction entropy on unlabeled test data. Our entropy and similarity based mixing follows the same idea of using unlabeled target data to find mixing weights, but computes them from specialist predictions or embeddings without gradient-based optimization. We also ask whether a soup produced through better mixing weights is still better as a starting point for further adaptation via finetuning.

\vspace{-5pt}
\paragraph{Goegraphic or Location Shift.} 
Models trained on data from one partition often transfer poorly to others. This has been documented across a variety of applications \citep{devries2019does, koh2021wilds, harder2026benchmarking, bandi2018detection} where partitions could be different geographical regions, hospitals etc. Recent work \cite{purohit2025doesspatialdistributionpretraining, kaur2026pretrain} studies how the spatial distribution of pretraining data affects the performance and robustness of geospatial models. These works typically train and compare one model trained or finetuned on data from a single partition or pooled together across partitions -- instead, we consider the setting where data is split across partitions or locally finetuned models can be shared, and ask if and how their capabilities can be combined.

\vspace{-5pt}
\paragraph{Other Ways of Pooling Models.} Several other families of methods aim to achieve the same goal of combining models or data across different sources and make different tradeoffs to this end. Multi-task learning \citep{caruana1997multitask, ruder2017overview} attempts to train a single model concurrently across different data sources -- while this usually yields the best results, but requires all data to be centralized and more computational resources. 
Federated learning approaches such as FedAvg \cite{mcmahan2017communication} and its variants \cite{NEURIPS2020_564127c0, li2020federated} avoid centralizing data and, like souping, aggregate model parameters via (iterative) averaging. However, these approaches require synchronized communication and methods can fail under non-IID splits of data that our partitions can naturally induce \cite{zhao2018federated}. Model soups can be viewed as an extreme, one-shot variant of federated learning \citep{wortsman2022lofidistributedfinetuningcommunication} where parameters are combined only once, removing the need for synchronized communication.
Ensembles \citep{lakshminarayanan2017simple} combine model predictions instead of parameters. This leads to a more flexible approach, in that models need not share the same loss basin or even architecture -- however, this is at the cost of an inference cost that linearly increases with the number of models used in the ensemble.
Finally, a mixture of experts (MoE) \cite{jacobs1991adaptive, li2022branch} learns a router over a set of expert models, where each input is routed to a subset of these experts. This reduces the inference cost relative to an ensemble and allows for input-dependent specialization that a single model cannot achieve but the router must be extended and retrained whenever experts are added to the mixture.
On the other hand, model soups are only as expensive as a single model during inference while also allowing for the quick and seamless addition of models to the mix. The tradeoff to these advantages is the requirement of a shared architecture and pretrained initialization.

\section{Methodology}

\begin{table}[t]
\centering
\footnotesize
\setlength{\tabcolsep}{3pt}
\begin{tabularx}{\columnwidth}{@{} l >{\raggedright\arraybackslash}X l >{\raggedright\arraybackslash}X l @{}}
\toprule
Dataset & Task & Split by & Base model \\
\midrule
PASTIS~\cite{garnot2021panoptic}                         & Crop-type seg.      & Regional Tile        & OlmoEarth \\
FTW~\cite{kerner2025fields}                              & Field-boundary seg. & Country     & OlmoEarth \\
FMoW~\cite{christie2018functional}                       & Building cls.       & Continent   & OlmoEarth \\
TerraIncognita~\cite{beery2018recognition,gulrajani2020search} & Species cls.  & Camera loc. & DINOv3 \\
Camelyon17~\cite{bandi2018detection,koh2021wilds}        & Tumor cls.          & Hospital    & ViT-S/16  \\
\bottomrule
\end{tabularx}
\caption{Datasets used in this work, how they are split into partitions, and the pretrained model from which specialists are finetuned. OlmoEarth is OlmoEarth-v1-Base, and DinoV3 is the ViT-B/16 version. }
\label{tab:datasets}
\end{table}

\subsection{Background}

\paragraph{Model Soups.} A model soup refers to a model parameterized by some combination of the parameters of several trained or finetuned models. More formally, let $\theta^\ast$ be a pretrained model and $\theta_{1}, \dots, \theta_{n}$ be fine-tunings of $\theta^\ast$. Finetunings can differ from each other in many different ways \eg in the hyperparameters, loss functions, or data partitions used for finetuning. Then, a model soup might simply correspond to the average of the finetuned parameters \ie $\bar{\theta} = \frac{1}{n}\sum_{i=1}^{n}\theta_{i}$ which we call a uniform soup.
Additionally, we consider greedy soups \cite{wortsman2022model}, which start from the best performing specialist on the evaluation data and add the remaining specialists one at a time in decreasing order of their individual validation performance, keeping each only if it improves the soup’s performance. A greedy soup is therefore a uniform average of a subset of specialists, and reduces to the best specialist when no other specialist helps.

However, producing \textit{useful} model soups is often tricky -- models must be similar enough that souping them preserves useful structure yet diverse enough to yield meaningful improvements. This has also led to the development of more sophisticated souping methods, notably through the notion of a \textit{task vector} $\tau_{i} = \theta_{i} - \theta^{\ast}$, which captures task- (or partition-) specific changes in parameter space. We consider two such methods in this work:
\begin{enumerate}
    \item In Task Arithmetic (TA) \citep{ilharco2022editing}, the soup is computed as $\bar{\theta}_{TA} = \theta^{\ast} + \lambda\sum_{i=1}^{n}\tau_{i}$, where $\lambda$ is a scaling hyperparameter. By summing different $\tau_{i}$, we aim to combine task-specific information from different relevant tasks. Note that for task vectors, $\theta_{i}$ and $\theta^\ast$ do not include the prediction head.
    \item TIES-Merging \citep{yadav2023ties} uses the same computation as TA, but pre-processes the task vectors by resetting low magnitude elements to 0 and resolving sign disagreements before producing the soup. This is done in the hopes of reducing ``parameter interference'' \ie conflicts between different task-vectors in parameter space that might cancel out useful, task-specific signals. For TIES-Merging, the additional hyperparameter is $k$, which determines the fraction of task vector elements that are not set to 0.
\end{enumerate}

\vspace{-5pt}
\paragraph{Linear Mode Connectivity.} Combining the parameters of two models is meaningful only when they are \textit{linear mode connected}, \ie the loss along the straight line between the two parameter sets is not much bigger than the loss at either endpoint \citep{frankle2020linear}. In practice, models finetuned from the same pretrained initialization have been observed to lie in a shared low-loss basin \citep{neyshabur2020being}. If the models being souped lie in a common basin, so does their soup, and it may land closer to the basin’s center, where performance and robustness can exceed any individual solution \cite{wortsman2022model}.

While linear mode connectivity is a necessary condition for productive model soups, it is not sufficient -- there is no guarantee that a soup will perform better than the individual models, especially when accounting for distribution shifts and evaluating on unseen data, as we often do in this work.

\subsection{General Experiment Details}

\paragraph{Problem Setup.} We consider a setting where users seek models for their own target partitions $T \in \mathcal{T}$, and have access to a collection of models, each trained on data from another partition, but not the data itself. Concretely, let $\mathcal{S}$ be a set of $n$ source partitions and $\{\theta_1, \ldots, \theta_n\}$ be a set of source specialists, where each $\theta_i$ was fine-tuned from a shared pretrained model $\theta^\ast$ on the data of a single source partition $S_i \in \mathcal{S}$. 

For various datasets, we consider souping differently fine-tuned versions of a single base model, where the base model is a pre-trained foundation model (e.g. OlmoEarth for remote sensing tasks). We simulate the aforementioned setting by splitting a single dataset, based on available metadata, into subsets containing data from partition $S_i$.
Therefore, all specialists are finetuned for the same task and share the same architecture and label space, but each reflects the distribution of the partition on which it was trained.
The objective is to use specialists trained on source data to perform well on $T \in \mathcal{T}$. Target partitions are disjoint from source partitions. We consider scenarios where users have increasing levels of access to target data and training budgets and ask when and how soups can be a better choice than the available alternatives.

We list the datasets used in this study in \autoref{tab:datasets}. For all datasets except FTW and Camelyon17, we perform a leave-one-out evaluation -- one subset as the target partition and the remaining subsets as the source partitions, where each subset is used as the target partition once. For FTW, we use a completely disjoint set of 4 source and 4 target partitions. For Camelyon17, the validation and test splits are themselves the two target hospitals, so there is no held-out validation data for selection. We provide additional details about datasets and their precise setups in the \autoref{app:exp-setup}.

\begin{figure*}[!htbp]
    \centering
    \includegraphics[width=\linewidth]{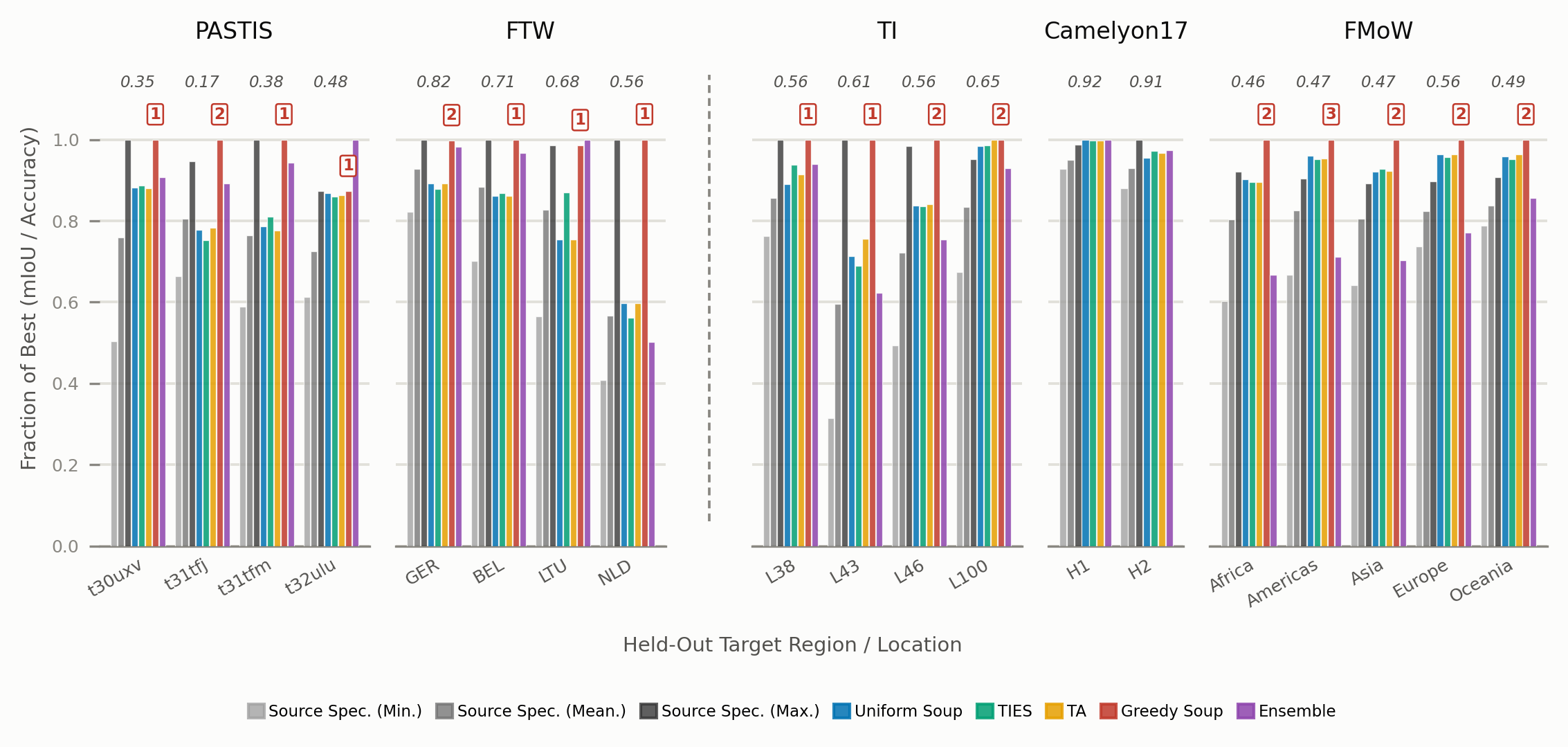}
    \caption{Performance of model soups, source specialists and a prediction ensemble of source specialists on held-out target partitions, as a fraction of the best strategy's performance. Models are not adapted after souping. The boxed, red number indicates the number of specialists used in the greedy soup, and the number above indicates the performance of the best strategy. The best source specialist usually outperforms the uniform soup. Greedy soups often select only the best specialist with the exception of FMoW, where soups also outperform the ensemble by a large margin. Results are averaged over three finetuning runs, and error bars are provided in \autoref{app:no-adaptation}.}
    \label{fig:all-datasets-ots}
\end{figure*}

\vspace{-5pt}
\paragraph{Specialists.} To produce specialists, we fully finetune the base model on the source partition's data. For further adaptation with labeled target data, we experiment with linear probing \cite{alain2016understanding}, low-rank adaptation (LoRA) \citep{hu2021lora}, and full finetuning. While linear probing is often used as a measure of the representational strength of a model backbone, this may not hold when there are significant distribution shifts involved \citep{odonnat2026layer} -- we primarily use it as a way to cheaply finetune model parameters to the target. We provide more details on the experimental setup in \autoref{app:exp-setup}.

\vspace{-5pt}
\paragraph{Evaluation.} We report mIoU for segmentation tasks (PASTIS and FTW)
and accuracy for classification tasks (FMoW, TerraIncognita and Camelyon17) on
held-out target data. Since a user can always deploy one of the available
specialists, we compare soups primarily to the best source specialist for each
target, and also report the mean and worst source specialist to show the
variation across specialists. When using target data, specialists and soups are adapted in the same way, so that any differences in performance stem only from the difference in initialization.
For TA and TIES-Merging, we sweep several values of the scaling factor $\lambda$ and $k$, and select the best performing soup for each target task and dataset -- more details are given in \autoref{app:ties-ta}.

\section{Minimal Target Data}
\label{sec:data-free}

First, we consider the most resource-constrained user who has no target training data, and can only evaluate models available to them. Here, one might expect the uniform or greedy model soup to help improve performance  -- indeed, model soups have shown success in doing so even without further finetuning to downstream tasks. Therefore, we investigate whether model soups can confer the same improvements in performance in our distributed-data settings.

\vspace{-5pt}
\paragraph{Experiment.} In \autoref{fig:all-datasets-ots}, we evaluate uniform soups, greedy soups, TIES-Merging and TA soups of $\{\theta_i\}_{S_i\in \mathcal{S}}$ on held-out target partitions $T\in \mathcal{T}$. This includes souping the specialist prediction heads where possible, as they share the same label space. For TIES-Merging and TA, we re-use the head from the uniform soup. We also compare the performance of various soups to the best source specialist, (which is a lower bound on greedy soup performance), the poorest performing specialist, and the average performance of specialists. Note that we do not build greedy soups on Camelyon17, as we use the validation and test splits as the two different target partitions.
Finally, we also compare to a prediction ensemble of all source specialists. which is an effective (but more expensive) alternative, where the predicted class probabilities of each specialist are averaged together. Note, however, that the ensemble’s inference cost grows linearly with the number of specialists -- it is therefore only an option if the user that can afford this cost at deployment.

\vspace{-5pt}
\paragraph{Results.} In most cases, uniform soups are outperformed by the best source specialists. On FTW, soups generally do worse than even the mean specialist performance. Furthermore, greedy soups often reduce to just the best source specialist -- \ie adding other strong specialists to the best one hurts performance. When they contain multiple specialists, improvements in performance are marginal. For both findings, we observe that FMoW is the exception -- uniform soups outperform source specialists on every target, and greedy soups always contain more than one source specialist.
TIES-Merging or TA can help, but improvements are unreliable and marginal. This differs from \cite{yadav2024matters}, which finds large variance across methods. We also revisit this in \autoref{app:15-specialists}, where we soup a larger number of specialists, which makes the effect of souping method more evident. 
Performance of ensemble methods is relatively unpredictable -- they outperform the best source specialists on segmentation tasks but not on most classification tasks.

\vspace{-5pt}
\paragraph{Takeaway.} The minimal target data setting described here is where much of the existing work evaluating model soups has found success. In contrast, we find that uniform soups are a significantly weaker option in the settings we consider. This is possibly because, unlike architectures like CLIP, we use models which employ task-specific prediction heads that are crucial for performance but can be brittle to distribution shifts. 

\begin{table}[tb]
\centering
\small
\begin{tabular}{lcccc}
\toprule
Dataset & Uniform & Similarity & Entropy & Mean Spec. \\
\midrule
PASTIS         & 1.09  & \textbf{0.00} & 1.61 & 4.00 \\
FTW            & 8.73  & \textbf{2.04} & 7.61 & 6.74 \\
TerraIncognita & 10.08 & 4.64 & \textbf{1.19} & 15.47 \\
FMoW           & 0.91  & \textbf{0.69} & 0.75 & 6.91 \\
\midrule
Overall Mean   & 4.95  & \textbf{1.78} & 2.67 & 8.20 \\
\bottomrule
\end{tabular}
\caption{For each dataset, we report the mean performance difference $(\times 100)$ between a selected strategy and the best performing strategy, without model adaptation. The mean is taken across all targets -- per-target results are provided in \autoref{app:weight-mixing-detailed}. Mean Spec. denotes the mean performance of all source specialists on the target. Weight mixing methods significantly improve over uniform soups and Mean Spec. without using labeled data.}
\label{table:mixing-weights-short}
\end{table}

For a user with no target data to train on, the best available option overall is usually the greedy soup, even if it often reduces to just the single best specialist. On some tasks, users might be better served by a prediction ensemble but their performance is unreliable and comes at a much larger inference cost. However, our results assume sufficient labeled data and computational budget to validate different models. For users without these resources, specialist evaluations, and in turn, greedy soups become unreliable. In such cases, uniform soups may be a ``safe-bet'': in \autoref{fig:all-datasets-ots}, we see that they outperform the mean source specialist performance on all datasets except FTW, where they fall just short. Furthermore, in the next section, we show how we can further improve soups when specialist evaluation is unreliable by using unlabeled data.

\section{Unlabeled Target Data}

Next, we consider the case of user who has no labeled data, but does have access to unlabeled data. Indeed, it is often true that plenty of unlabeled data is available, but the time, resources and/or expertise required to obtain labels is not. In this case, users may not have sufficient labeled data to reliably evaluate specialists and construct greedy soups. To remedy such cases, we show how users can leverage unlabeled data to improve uniform soups without requiring any labeled data for validation. 

Instead of uniformly-weighted soups, we now consider soups of the form $\bar{\theta}(w) = \sum_{i} w_i \theta_i$, where $w_i$ is the proportion
of the specialist weights $\theta_i$ in the soup and $\sum_i w_i = 1$. We call $w = \{w_i\}$ the \textit{mixing weights} of the soup.
We also show two methods to find good mixing weights that correspond to two different data availability assumptions -- entropy-weighted mixing which requires only unlabeled target data, and similarity-weighted mixing which can additionally use information from unlabeled source data. Below, we describe these methods in a segmentation setting but they naturally extend to classification settings as well.

\begin{enumerate}[itemsep=1.5ex]
    \item \textbf{Entropy-weighted mixing:} Using each source specialist $S \in \mathcal{S}$, we compute a forward pass on the target data to produce, for each pixel $j$, class probabilities $p_j^{(S)}(c)$ over the label space of $C$ classes. For pixel $j$, we then compute the entropy $H_j^{(S)} = -\sum_{c=1}^{C} p_j^{(S)}(c) \log p_j^{(S)}(c)$ and the mean entropy over all $N$ pixels $H(S) = \frac{1}{N}\sum_j H_j^{(S)}$. Finally, we compute the mixing weights as $w = \text{softmax}(-H(S))$. Note that entropy-weighted mixing requires only unlabeled target data.

    \item \textbf{Similarity-weighted mixing:} Using the backbone of each source specialist $S\in \mathcal{S}$, we compute mean embeddings \ie we take the mean over the per-patch embeddings on the data from source $S$ and target data, over all samples. Then, we compute the cosine distance $d(S)$ between the mean embeddings, and finally compute the mixing weights as $w = \text{softmax}(-d(S))$. Note that this does not require the source data itself to be shared with the user – only the mean embedding corresponding to each source partition, which could be computed and shared alongside the source specialist.
\end{enumerate}

\paragraph{Experiment.} We produce soups via uniform souping, entropy-weighted, and similarity-weighted mixing, and evaluate them on target partitions and compare the mixed-weight soup  to the uniform soup and mean source specialist performance for each target. For each target in a dataset, we take the difference between a particular method and the best method and show the average across targets in \autoref{table:mixing-weights-short}.

\vspace{-5pt}
\paragraph{Can unlabeled data find mixing weights that improve over uniform soups?} Yes. Both entropy- and similarity-weighted mixing match or improve performance over uniform souping by large margins. Similarity-weighted mixing improves performance on most targets, while entropy-based mixing is less reliable which signals the value of source data to the optimization process -- however, the optimal strategy still depends on the task and the target partition.

\vspace{-5pt}
\paragraph{Takeaway.} Model soups can be a valuable tool for a user who has unlabeled target data but cannot afford the resources to label the data and/or train a model -- this is a common situation encountered in practice. Optimizing the mixing weights of the soup is an inexpensive and worthwhile step, as entropy-weighted mixing requires only forward passes of the specialist models. If source partitions provide the mean embedding on their own data, the mixing weights can often be further improved using similarity-weighted mixing. Furthermore, we emphasize that weight mixing offers a way to find better soups using unlabeled data when evaluation and greedy soup construction may be unreliable.

\begin{figure*}[!htbp]
    \centering
    \includegraphics[width=\linewidth]{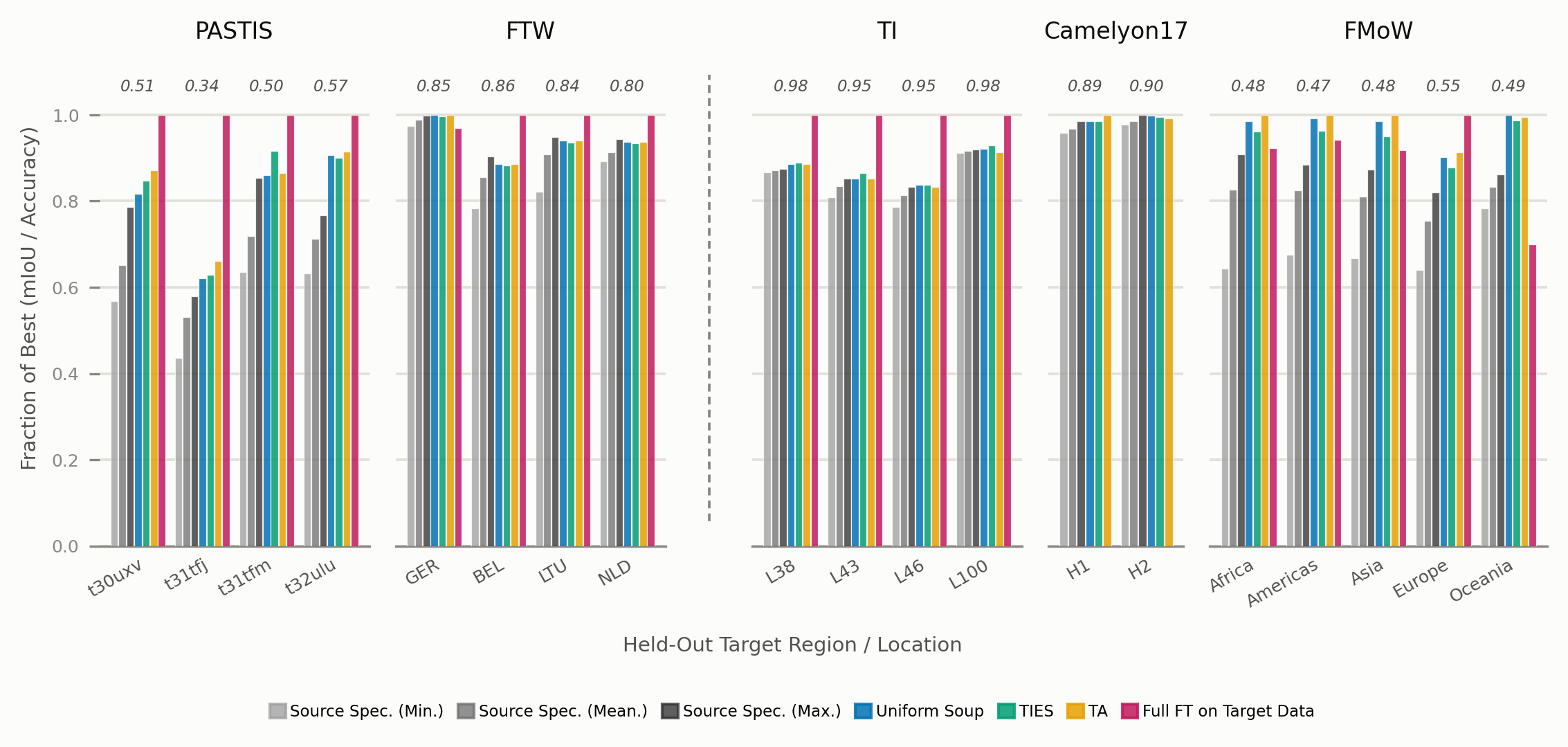}
    \caption{Performance of model soups and source specialists after linear probing on labeled target data. For each target, we show the best, mean and worst source specialist after LP, alongside soups produced via uniform souping, TIES-Merging and Task Arithmetic (TA) after LP. Now, soups match or outperform the best source specialist on most targets. Stars indicate the in-distribution ceiling \ie a full finetuning of the pretrained model on the target data. Results are averaged over three finetuning runs, and we provide error bars in \autoref{app:lp}.}
    \label{fig:all-datasets-lp}
\end{figure*}

\section{Labeled Target Data}

So far, we have considered the situations of users who do not have access to labeled training data, where they must decide which model (or combination of models) to deploy, without any further adaptation. However, for a user who has labeled training data and can afford to train or finetune a model, the question changes: should a user adapt the pretrained model, one of the specialists, or a soup? 
Prior work has shown that soups can be better initializations than the pretrained model when the constituent models are finetuned on different NLP tasks \citep{Choshen22, DonYehiya23}, and that recycling finetunings can improve out-of-distribution generalization \cite{rame2023model}. It is unclear whether these findings carry over when specialists solve the same task on different partitions, and, more importantly for a practitioner, whether a soup is a better starting point than simply adapting the best available specialist.

\subsection{Linear Probing}

We first consider the user who can only afford a small training budget to adapt a foundation model to their partition, and hence decides to perform linear probing (LP) starting from a finetuned specialist or a soup. Considering the same experiment setup from \autoref{sec:data-free} as the starting point, we use the labeled target data to perform LP starting from the specialists and soups -- the uniform soup prediction head is used as a ``warm-start'' for LP for all souping methods.
In this setting, we see that the picture continues to evolve in favor of model soups -- LP-adapted soups can now match or outperform the best source specialists on most target partitions across all the datasets we evaluate on. Specifically, on PASTIS, they beat the best source specialist + LP on 3 out of 4 tiles, in contrast to \autoref{fig:all-datasets-ots}, where the soup never beats the best specialist. We see similar results on TerraIncognita, Camelyon and FMoW. On FTW, where the soup previously struggled to beat the mean specialist performance, now comes close to matching the best source specialist after linear probing on all targets.

This result is particularly valuable for users on a limited training budget. The best performing source specialist can change from target to target and it may not continue to be the best specialist after LP. Hence, one would have to perform LP on \textit{all} source specialists to ascertain the best model to adapt. However, for a given target, the soup is a constant backbone and still matches or outperforms every specialist -- hence, the user can confidently pick a single model, the soup, to adapt to their target partition. This contrasts with the setting without adaptation, where greedy soups usually reduce to a single specialist: specialists that do not combine well before adaptation become useful once the soup’s prediction head is adapted to the target partition.

\begin{table}[t]
\centering
\small
\begin{tabular}{lcccc}
\toprule
Dataset & Uniform & Similarity & Entropy & Spec.* \\
\midrule
PASTIS         & \textbf{0.21} & 1.70 & 3.48 & 3.06 \\
FTW            & \textbf{0.00} & 3.59 & 5.24 & 2.76 \\
TerraIncognita & 0.41 & 0.24 & \textbf{0.00} & 0.88 \\
FMoW           & \textbf{0.00} & 1.39 & 1.16 & 5.09 \\
\midrule
Overall Mean   & \textbf{0.15} & 1.71 & 2.39 & 3.07 \\
\bottomrule
\end{tabular}
\caption{Mean performance gap $\times 100$ for each dataset between a selected strategy and the best performing strategy, after LP on target data. Spec.* is the best source specialist. Mean is taken across all targets -- per-target results are provided in \autoref{app:weight-mixing-detailed}. Gains from weight mixing strategies do not survive further adaptation. Overall, uniform soups are the most reliable starting points for linear probing across most tasks.}
\label{table:mixing-weights-lp-short}
\end{table}

\paragraph{Which soup should the user start from?} In \autoref{table:mixing-weights-short}, we saw that uniform soups could be significantly improved by optimizing their mixing weights with unlabeled data. Users often have some mix of labeled and unlabeled data and would be interested in leveraging both. This prompts us to consider whether the improvements from weight mixing and linear probing are complementary \ie are soups improved via weight mixing also better starting points for LP? 

\begin{table*}[t]
\centering
\footnotesize
\renewcommand{\arraystretch}{1.15}
\newlength{\soupLabelW}
\settowidth{\soupLabelW}{t30uxv}
\newcolumntype{L}{>{\raggedright\arraybackslash}p{\soupLabelW}}
\begin{subtable}[t]{0.245\linewidth}
\centering
\setlength{\tabcolsep}{2pt}
\resizebox{\linewidth}{!}{%
\begin{tabular}{Lrrrrr}
\toprule
Tile & Pre. & Spec. & Van. & TIES & TA \\
\midrule
\multicolumn{6}{c}{LoRA} \\
\midrule
t30uxv & 0.515 & 0.479 & \textbf{0.525} & 0.514 & 0.510 \\
t31tfj & \textbf{0.331} & 0.329 & 0.325 & 0.318 & 0.328 \\
t31tfm & 0.500 & 0.501 & \textbf{0.514} & 0.511 & 0.512 \\
t32ulu & \textbf{0.586} & 0.569 & \textbf{0.586} & 0.582 & 0.581 \\
 & & & & & \\
\midrule
\multicolumn{6}{c}{Full Finetuning} \\
\midrule
t30uxv & 0.508 & 0.473 & \textbf{0.536} & 0.523 & 0.527 \\
t31tfj & 0.343 & 0.338 & 0.359 & 0.334 & \textbf{0.362} \\
t31tfm & 0.495 & 0.491 & 0.516 & \textbf{0.519} & 0.514 \\
t32ulu & 0.572 & 0.560 & 0.593 & 0.596 & \textbf{0.604} \\
 & & & & & \\
\bottomrule
\end{tabular}}
\caption{PASTIS}
\label{tab:pastis-soup-full-ft}
\end{subtable}
\hfill
\begin{subtable}[t]{0.245\linewidth}
\centering
\setlength{\tabcolsep}{2pt}
\resizebox{\linewidth}{!}{%
\begin{tabular}{Lrrrrr}
\toprule
Ctry. & Pre. & Spec. & Van. & TIES & TA \\
\midrule
\multicolumn{6}{c}{LoRA} \\
\midrule
GER & 0.810 & 0.844 & 0.843 & \textbf{0.847} & 0.845 \\
BEL & 0.745 & 0.854 & 0.853 & 0.854 & \textbf{0.856} \\
LTU & 0.759 & 0.841 & \textbf{0.845} & 0.839 & 0.841 \\
NLD & 0.747 & 0.810 & \textbf{0.814} & 0.809 & \textbf{0.814} \\
 & & & & & \\
\midrule
\multicolumn{6}{c}{Full Finetuning} \\
\midrule
GER & 0.822 & 0.840 & 0.841 & \textbf{0.844} & \textbf{0.844} \\
BEL & 0.862 & 0.862 & 0.861 & 0.864 & \textbf{0.867} \\
LTU & 0.839 & 0.842 & \textbf{0.850} & 0.848 & 0.846 \\
NLD & 0.800 & 0.816 & 0.821 & \textbf{0.823} & 0.820 \\
 & & & & & \\
\bottomrule
\end{tabular}}
\caption{FTW}
\label{tab:ftw-soup-full-ft}
\end{subtable}
\hfill
\begin{subtable}[t]{0.245\linewidth}
\centering
\setlength{\tabcolsep}{2pt}
\resizebox{\linewidth}{!}{%
\begin{tabular}{Lrrrrr}
\toprule
Cont. & Pre. & Spec. & Van. & TIES & TA \\
\midrule
\multicolumn{6}{c}{LoRA} \\
\midrule
AF & 0.455 & 0.416 & 0.454 & 0.432 & 0.441 \\
AM & 0.471 & 0.464 & 0.492 & 0.494 & 0.470 \\
AS & 0.474 & 0.443 & 0.479 & 0.459 & 0.466 \\
EU & 0.558 & 0.559 & 0.578 & 0.560 & 0.586 \\
OC & 0.317 & 0.347 & 0.397 & 0.386 & 0.380 \\
\midrule
\multicolumn{6}{c}{Full Finetuning} \\
\midrule
AF & 0.440 & 0.408 & \textbf{0.488} & 0.472 & 0.469 \\
AM & 0.444 & 0.426 & \textbf{0.498} & 0.448 & 0.491 \\
AS & 0.443 & 0.429 & \textbf{0.488} & 0.477 & 0.470 \\
EU & 0.548 & 0.550 & \textbf{0.591} & 0.554 & 0.578 \\
OC & 0.341 & 0.426 & \textbf{0.494} & 0.444 & 0.483 \\
\bottomrule
\end{tabular}}
\caption{FMoW}
\label{tab:fmow-soup-full-ft}
\end{subtable}
\hfill
\begin{subtable}[t]{0.245\linewidth}
\centering
\setlength{\tabcolsep}{2pt}
\resizebox{\linewidth}{!}{%
\begin{tabular}{Lrrrrr}
\toprule
Dom. & Pre. & Spec. & Van. & TIES & TA \\
\midrule
\multicolumn{6}{c}{LoRA} \\
\midrule
L38  & 0.933 & 0.933 & 0.938 & 0.937 & 0.934 \\
L43  & 0.879 & 0.886 & 0.891 & 0.893 & 0.885 \\
L46  & 0.881 & 0.891 & 0.885 & 0.890 & 0.885 \\
L100 & 0.963 & 0.955 & 0.957 & 0.961 & 0.965 \\
 & & & & & \\
\midrule
\multicolumn{6}{c}{Full Finetuning} \\
\midrule
L38  & \textbf{0.980} & 0.968 & 0.973 & 0.971 & 0.971 \\
L43  & \textbf{0.955} & 0.910 & 0.928 & 0.937 & 0.930 \\
L46  & \textbf{0.955} & 0.916 & 0.927 & 0.929 & 0.924 \\
L100 & \textbf{0.985} & 0.972 & 0.975 & 0.982 & 0.974 \\
 & & & & & \\
\bottomrule
\end{tabular}}
\caption{TerraIncognita}
\label{tab:terra-soup-full-ft}
\end{subtable}
\caption{LoRA and full finetuning on labeled target data, initialized from the pretrained model (Pre.), the best source specialist (Spec.), or from soups produced via uniform souping (Van.), TIES-Merging and Task Arithmetic (TA). FMoW continents are Africa (AF), the Americas (AM), Asia (AS), Europe (EU) and Oceania (OC). Souping improves over the pretrained initialization on most targets, with the exception of TerraIncognita under full finetuning. Results are averaged over three runs, with error bars provided in \autoref{app:lora-full-ft}.}
\label{tab:soup-full-ft-all}
\end{table*}

We find that they are not. Looking at \autoref{table:mixing-weights-lp-short} columns, LP closes much of the performance gap between the various soups, and the soups that perform best before adaptation are rarely the best after adaptation. In fact, in most cases, uniform mixing, which was previously the weakest option, leads to the reliably strong performance after adaptation. 

We also note that for some targets, performance degrades after LP – we hypothesize that this is due to a mismatch between the features represented by the frozen backbone and the target task, which further speaks to the difficulty of the distribution shifts considered here and is supported by past work \citep{kumar2022fine, odonnat2026layer}.

\subsection{Full Finetuning}
Finally, we consider users with sufficiently large training budgets to finetune all the parameters of a foundation model on their labeled target data. Fully finetuning a pretrained foundation model on target data \ie creating a target specialist is the natural approach to take -- indeed as \autoref{fig:all-datasets-lp} shows us, this is hard to outperform, even when performing LP on labeled target data. Can users create a better target specialist by instead finetuning the soup?

Consistent with results in \cite{Choshen22}, we find that soups are often a better initialization for full finetuning than the pretrained model -- see \autoref{tab:soup-full-ft-all}. On all tasks except TerraIncognita we see at least modest improvements in performance across most targets. Importantly, this comes at no additional cost to the user -- in effect, it is only the initial weights of the pretrained foundation model that have changed. Hence, even for users who have access to labeled target data \textit{and} sufficient computational budgets, soups are an option worth considering. Similar to \autoref{fig:all-datasets-lp}, the choice of souping method does not affect the performance of the soup after adaptation.

\subsection{LoRA}

Linear probing is economical, but adapting only the prediction head is often too weak an adaptation, especially under distribution shifts while full finetuning can be too expensive. LoRA offers a middle ground for users who cannot afford a full finetuning but would still like to economically adapt their foundation model backbones. We compare LoRA on a soup of source specialists to LoRA on the pretrained model. Overall, we see the same general trends as full-finetuning -- LoRA with soups results in modest gains over LoRA starting from the pretrained model, and the souping method has no significant effects on the performance of the adapted soup. Interestingly, on PASTIS and FMoW, we see that LoRA often outperforms full-finetuning when starting from the pretrained model -- similar observations have been made by past work when comparing full finetuning to LoRA for geospatial foundation models \cite{martiescofet2025finetunesmarterharderparameterefficient}. In both cases, our training sets are also relatively small, which could lead to overfitting in the full finetuning case. Even so, soups continue to outperform or at least match the pretrained foundation models after adaptation.

\section{Conclusion}

In this work, we studied and evaluated model soups in the context of geographic and location shift, where the soups combine specialists finetuned on different partitions of the same task. Across a variety of domains and tasks, we show that the model soups can be useful to users with different constraints on the type of data and training budgets available to them.
With no training data, uniform soups are usually beaten by the best specialist, which often coincide with the greedy soup. However, greedy soups rely on the availability of sufficient labeled data for specialist evaluation, which is often unavailable. In this context, soups can be viewed as a ``safe bet'' against blindly picking a specialist model -- indeed, on most tasks, we find that soups outperform the mean specialist performance. Furthermore, we show how unlabeled data can be leveraged to optimize the mixing weights of the soup and outperform uniform soups, even when specialists cannot be reliably evaluated. For users with access to sufficient labeled data for finetuning, soups match or outperform the best specialist after linear probing and are better initializations for full finetuning and LoRA than the original foundation model weights. Here, we find that the gains from weight mixing are incompatible with those from finetuning, making uniform soups the most reliable option.

\paragraph{Future Work and Limitations.} We make partitions by splitting existing datasets, which may not be completely realistic in how they capture unequal data quality and label noise. Future work could validate our findings and methods in truly real-world settings. Several model souping and merging methods proposed in prior work could improve the quality of model soups. Different methods have different data and computational resource requirements, and it would be instructive to see which of them could fit and perform well in the settings we consider. We do not study the effect of souping on privacy, security or fairness, which are important considerations in real-world settings. Our work could be extended to several other kinds of partitions \eg temporal, different sensors, or even hubs with many heterogenous specialists. Finally, work into incorporating additional metadata could improve the effectiveness of model soups.

% \section*{LLM Usage Statement}

% The authors take full responsibility for all submitted content in this manuscript. Large Language Models (LLMs) and AI tools were used in a generative capacity for code
% and implementation, with all tool-generated work reviewed, edited, and approved by the authors. Additionally, AI tools were used in an assistive capacity to edit and refine experimental analyses and visual materials/figures. AI tools were not used for literature review and citations, dataset creation or annotation, or the development of research ideas, hypotheses, claims, or conclusions.

\section*{Acknowledgements}
The authors would like to thank Ruth Crasto for helpful feedback and discussions. 
GI and DR are supported in part by the Natural Sciences and Engineering Research Council of Canada (NSERC) Discovery grant and the Canada CIFAR AI Chairs
program. ES is also supported by a Canada CIFAR AI Chair and the NSERC Discovery Grant (RGPIN-2025-06878).
The authors acknowledge
material support from NVIDIA and Intel in the form of computational resources.
This research was enabled in part by compute resources, software, and technical help provided by Mila (mila.quebec).

{
    \small
    \bibliographystyle{ieeenat_fullname}
    \bibliography{main}
}


\clearpage
\setcounter{page}{1}
\maketitlesupplementary

\section{Per-Dataset Details and Experimental Setup}
\label{app:exp-setup}

\subsection{TIES and Task Arithmetic}
\label{app:ties-ta}

For TIES-Merging and Task Arithmetic, we sweep values of $\lambda = \{{0.05, 0.1, 0.15, 0.2, 0.25, 0.3, 0.4, 0.5, 0.7, 1.0}\}$ and $k = \{0.2, 0.5, 0.8\}$ respectively for each target and select the values that lead to the best validation set performance on each target tile. For TIES-Merging, we fix $\lambda=1.0$ based on prescriptions in \cite{yadav2023ties}. We sweep values separately for the no adaptation and linear probing settings, picking the values that give the best validation performance after finetuning. We use the same values picked for linear probing across for LoRA and full-finetuning as well.

On some datasets, we consistently see a large difference in the values of $K$ chosen by the sweep -- when evaluating without adaptation, task vector elements are aggressively zeroed out, keeping only a small fraction of the values intact. In contrast, a much larger fraction of the values are kept when optimizing performance after adaptation. Regardless, in both cases, we find only small differences in performance between the competing methods when compared to uniform averaging. Indeed, a uniform soup is the same as TA with $\lambda = 1/|\mathcal{S}|$, where $\mathcal{S}$ is the set of specialists used as soup ingredients \ie TA tends to result in a uniform soup in many cases.

\subsection{PASTIS}
\label{app:pastis}
PASTIS is a remote sensing benchmark dataset for semantic segmentation of agricultural parcels from satellite time series imagery, where each pixel must be classified into 1 of 18 crop classes. Data is sourced from 4 different tiles of the French metropolitan area, which lets us evaluate model soups on a relatively local geographic scale. 

We crop the $128\times128$ source patches to $64\times64$, and use a patch size of $4$.

Each specialist is a finetuning of OlmoEarth-v1-Base on data sourced from one of the four tiles: t30uxv, t31tfj, t31tfm, t32ulu.   The foundation model is finetuned for 50 epochs using the AdamW optimizer, at a learning base learning rate of $1e-3$ for $50$ epochs using the cross-entropy loss; the learning rate is decayed by a multiplicative factor of $0.2$ when the loss plateaus for $2$ epochs, with a cooldown of $10$ epochs. Following \cite{herzog2025olmoearthstablelatentimage}, we also keep the backbone frozen for the first $20\%$ of the epochs, decaying the learning rate by a factor of $0.1$ after unfreezing. We use a batch size of $1$.

For linear probing, the prediction head is trained for $10$ epochs at a learning rate of $1e-2$, while the backbone is kept frozen. For LoRA, we use a rank $r=8$ and scaling multiplier $\alpha=16$, and train for $15$ epochs at a learning rate of $1e-3$. For full finetuning of soups, we train for $15$ epochs, keeping other hyperparameters the same as when training specialists from a pretrained foundation model.

\begin{table}[h]
\centering
\caption{PASTIS}
\begin{tabular}{l c c}
\toprule
Target & TA$(\lambda)$ & TIES$(K)$ \\
\midrule
\multicolumn{3}{c}{No Adaptation} \\
\midrule
t30uxv & $0.3$ & $0.2$ \\
t31tfj & $0.25$ & $0.2$ \\
t31tfm & $0.3$ & $0.2$ \\
t32ulu & $0.3$ & $0.2$ \\
\midrule
\multicolumn{3}{c}{With Adaptation} \\
\midrule
t30uxv & $0.3$ & $0.8$ \\
t31tfj & $0.25$ & $0.8$ \\
t31tfm & $0.3$ & $0.8$ \\
t32ulu & $0.3$ & $0.8$  \\
\bottomrule
\end{tabular}
\end{table}

\subsection{Fields of The World - Benchmark Dataset (FTW)}
\label{app:ftw}
FTW-Benchmark (or simply FTW) is a dataset consisting of labeled agricultural field boundaries, where the task is to automatically detect such field boundaries (i.e. segmentation across 2 classes). The complete dataset spans 4 continents and 24 countries, with most data concentrated in European countries. Each specialist is fine-tuned on data sourced from a single country, allowing us to evaluate model soups on a larger geographic scale (across countries) compared to PASTIS. Furthermore, the large number of possible specialists offer a unique opportunity to evaluate the quality of soups when numerous specialists of varying quality are present, and consequently, presents challenges in specialist selection for soups.

Each specialist is a finetuning of OlmoEarth-v1-Base on data sourced from a single country. In the main paper, we primarily use Denmark, Latvia, Croatia, and Estonia as the source countries, and Germany, Belgium, Lithuania and Netherlands as the target countries. 

The foundation model is finetuned for $25$ epochs using the AdamW optimizer, at a learning base learning rate of $1e-3$ for 50 epochs using the cross-entropy loss; the learning rate is decayed by a multiplicative factor of $0.2$ when the loss plateaus for $2$ epochs, with a cooldown of $10$ epochs. Following \cite{herzog2025olmoearthstablelatentimage}, we also keep the backbone frozen for the first $20\%$ of the epochs, decaying the learning rate by a factor of $0.1$ after unfreezing. We use a batch size of $1$. We use a patch size of $4$ across experiments.

We do $10$ epochs of linear probing at a learning rate of $1e-2$. For LoRA, we use a rank $r=8$ and scaling multiplier $\alpha=16$, and train for $15$ epochs at a learning rate of $5e-4$. For full finetuning of soups, we train for $15$ epochs, keeping other hyperparameters the same as when training specialists.

\begin{table}[h]
\centering
\caption{FTW (Fields of The World)}
\begin{tabular}{l c c}
\toprule
Target & TA$(\lambda)$ & TIES$(K)$  \\
\midrule
\multicolumn{3}{c}{No Adaptation} \\
\midrule
Germany     & $0.25$ & $0.2$ \\
Belgium     & $0.25$ & $0.2$ \\
Lithuania   & $0.2$ & $0.2$ \\
Netherlands & $0.3$ & $0.2$ \\
\midrule
\multicolumn{3}{c}{With Adaptation} \\
\midrule
Germany     & $0.25$ & $0.8$ \\
Belgium     & $0.25$ & $0.8$ \\
Lithuania   & $0.25$ & $0.8$ \\
Netherlands & $0.3$ & $0.8$ \\
\bottomrule
\end{tabular}
\end{table}

\subsection{Functional Map of the World (FMoW)}

Functional Map of the World (FMoW) is a large-scale, labeled dataset, where the goal is to classify satellite images of buildings based on their function, into 1 of 62 categories. We use the version of the FMoW dataset provided by the WILDS benchmark. 
 
Here, we make each specialist by finetuning OlmoEarth-v1-Base on data from a different continent (Africa, Americas, Asia, Europe and Oceania), which lets us evaluate model soups on the largest scale. In contrast to the aforementioned datasets, it provides us with a classification remote sensing task to benchmark results on, in addition to presenting challenges in the form of label imbalances across partitions.

To operate in a realistic finetuning setting, we randomly sample $10$k images per continent to make our partitions, with a constant seed across different training runs for the same specialist  \ie error bars do not capture variation in dataset, only different finetuning initializations. The foundation model is finetuned for $25$ epochs (including a warmup of $2$ epochs) using the AdamW optimizer, at a base learning rate of $1e-3$ and a batch size of $8$, using the cross-entropy loss. The learning rate is decayed by a multiplicative factor of $0.2$ when the loss plateaus for $2$ epochs, with a cooldown of $10$ epochs. Following \cite{herzog2025olmoearthstablelatentimage}, we also keep the backbone frozen for the first $20\%$ of the epochs, decaying the learning rate by a factor of $0.1$ after unfreezing. We use a batch size of $1$.  We use a patch size of $4$ across experiments.

We do $25$ epochs of linear probing, continuing at a learning rate of $1e-3$.

\textbf{\begin{table}[h]
\centering
\caption{FMoW-Sentinel}
\begin{tabular}{l c c}
\toprule
Target & TA$(\lambda)$ & TIES$(K)$ \\
\midrule
\multicolumn{3}{c}{No Adaptation} \\
\midrule
Africa   & $0.4$ & $0.8$ \\
Americas & $0.25$ & $0.8$ \\
Asia     & $0.3$ & $0.8$ \\
Europe   & $0.25$ & $0.8$ \\
Oceania  & $0.3$ & $0.8$ \\
\midrule
\multicolumn{3}{c}{With Adaptation} \\
\midrule
Africa   & $0.3$ & $0.8$ \\
Americas & $0.25$ & $0.8$ \\
Asia     & $0.2$ & $0.8$ \\
Europe   & $0.2$ & $0.8$ \\
Oceania  & $0.25$ & $0.8$ \\
\bottomrule
\end{tabular}
\end{table}}

\subsection{TerraIncognita} 
\label{app:ti}

To consider applications of our setup outside of remote sensing, we consider data spread across from different camera trap locations by evaluating model soups on the DomainBed \cite{gulrajani2020search} version of the TerraIncognita. Camera trap images are sourced from 4 different camera trap locations (L38, L43, L46, L100) in the American Southwest, and are classified into 10 different animal classes. 

Each specialist is a DinoV3-ViT/B16 finetuned on data from a single camera trap location. The backbone is left unfrozen, and models are trained at a base learning rate of $5e-5$ for 10 epochs, with a linear warmup of $2$ epochs followed by a cosine decay. For linear probing, we use a learning rate of $1e-3$ for $5$ epochs. We use the AdamW optimizer, and a batch size of $32$.

\begin{table}[h]
\centering
\caption{TerraIncognita}
\begin{tabular}{l c c }
\toprule
Target & TA$(\lambda)$ & TIES$(K)$ \\
\midrule
\multicolumn{3}{c}{No Adaptation} \\
\midrule
L38  & $0.5$ & $0.2$ \\
L43  & $0.5$ & $0.2$ \\
L46  & $0.5$ & $0.2$ \\
L100 & $0.4$ & $0.2$ \\
\midrule
\multicolumn{3}{c}{With Adaptation} \\
\midrule
L38  & $0.3$ & $0.2$ \\
L43  & $0.3$ & $0.2$ \\
L46  & $0.3$ & $0.2$ \\
L100 & $0.25$ & $0.2$ \\
\bottomrule
\end{tabular}
\end{table}

\subsection{Camelyon17}
\label{app:camelyon}

For another instance outside of remote sensing, we look at the WILDS edition of the Camelyon17 dataset, where the task is to predict if the given region of tissue contains any tumor tissue. Data is sourced from 5 hospitals where, in the original setting, The task uses data from 3 hospitals (H0, H3, H4) as the train set, 1 (H1) for validation and 1 (H2) as the test set.

We consider specialists that are each trained on a single hospital from the train set, and use the validation and test hospitals as the two target hospitals. This task can be especially challenging since hospitals differ in how they collect and process data. We use a ViT-S/16 as our pretrained foundation model, and finetuning for $10$ epochs, at a learning rate of $1e-4$, using SGD with momentum $0.9$. We use a batch size of $32$ for training. We also do linear probing on target data at a learning rate of $1e-4$ for 10 epochs. 

For Camelyon17 does not have an explicit validation set for the two target hospitals -- exceptionally in this case, optimal values for TIES Merging and Task Arithmetic are selected directly on the target hospital test sets. 

\begin{table}[h]
\centering
\caption{Camelyon17}
\begin{tabular}{l c c}
\toprule
Target & TA$(\lambda)$ & TIES$(K)$ \\
\midrule
\multicolumn{3}{c}{No Adaptation} \\
\midrule
H1 & $0.3$ & $0.8$ \\
H2 & $0.3$ & $0.8$ \\
\midrule
\multicolumn{3}{c}{With Adaptation} \\
\midrule
H1 & $0.4$ & $0.8$ \\
H2 & $0.4$ & $0.8$ \\
\bottomrule
\end{tabular}
\end{table}

% \clearpage

\onecolumn

\section{Souping A Large Number of Specialists}
\label{app:15-specialists}

\begin{figure}[!htbp]
    \centering
    \includegraphics[width=0.75\linewidth]{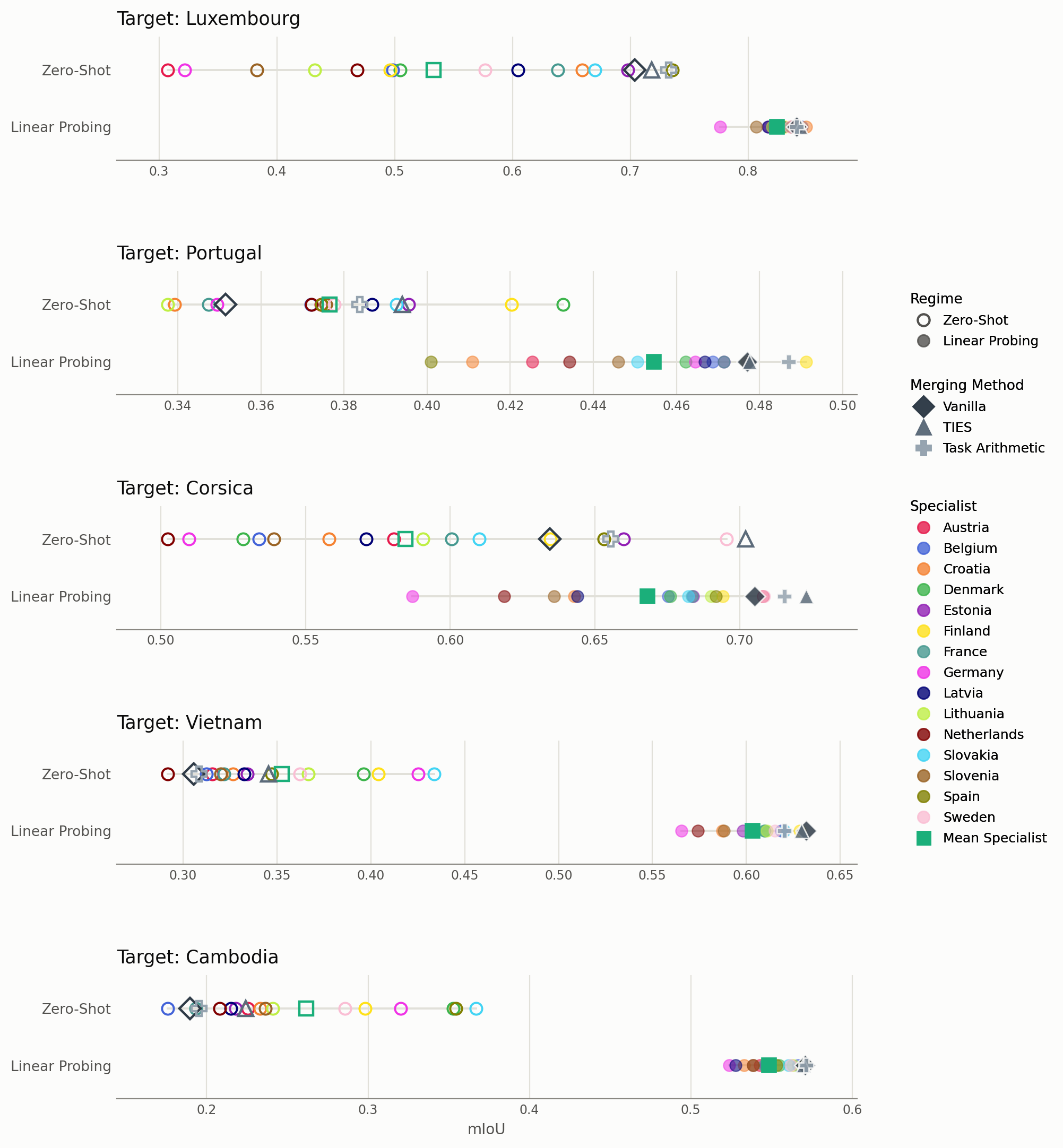}
    \caption{Souping 15 specialists on the different targets of the FTW dataset. Model soup performance continues to be weak and unpredictable without adaptation, but interference mitigating strategies like TIES-Merging become more effective. In the linear probing setting, model soups are robust to the wide range of specialist performance, and are consistently competitive with the best source specialists.}
    \label{fig:15spec}
\end{figure}

Do our empirical findings hold when a large number of specialists are souped? In \autoref{fig:15spec}, we evaluate model soups and specialists without adaptation and with LP when souping 15 source specialists on the FTW dataset and evaluate on 5 held out target countries. In settings where a large number of models are merged, parameter-space interference is a well-documented problem and several approaches have been proposed to alleviate it \citep{yadav2023ties, yadav2024matters} -- indeed, we find that TIES-Merging generally improves soup performance over vanilla averaging and Task Arithmetic when no further finetuning is done. Even so, our broader observations hold \ie soups are generally outperformed by existing source specialists.
In the LP settings, we continue to see that model soups are incredibly robust to specialist quality -- even when the range specialist performance numbers varies substantially, model soups continue to match or outperform most specialists after linear probing. We also note that relative to the data-free setting, the gap between different souping methods significantly shrinks with linear probing.

\clearpage

\section{No Adaptation: Detailed Results}
\label{app:no-adaptation}

Here we provide results on souping with no further adaptation with error bars (standard deviation) over three specialist finetuning runs for the datasets used in the main paper.

\begin{table*}[h!]
  \centering
  \caption{PASTIS: No Adaptation}
  \resizebox{\textwidth}{!}{%
  \begin{tabular}{l cccc ccc}
    \toprule
    Target Tile $\downarrow$ & t30uxv & t31tfj & t31tfm & t32ulu & Uniform Soup & TIES & TA \\
    \midrule
    t30uxv & -- & $0.177 \pm 0.036$ & $0.273 \pm 0.001$ & $0.352 \pm 0.009$ & $0.310 \pm 0.015$ & $0.312 \pm 0.021$ & $0.310 \pm 0.013$ \\
    t31tfj & $0.110 \pm 0.003$ & -- & $0.156 \pm 0.004$ & $0.133 \pm 0.002$ & $0.129 \pm 0.002$ & $0.124 \pm 0.002$ & $0.129 \pm 0.002$ \\
    t31tfm & $0.268 \pm 0.002$ & $0.225 \pm 0.021$ & -- & $0.382 \pm 0.005$ & $0.300 \pm 0.006$ & $0.309 \pm 0.003$ & $0.296 \pm 0.007$ \\
    t32ulu & $0.333 \pm 0.008$ & $0.296 \pm 0.054$ & $0.422 \pm 0.002$ & -- & $0.419 \pm 0.017$ & $0.415 \pm 0.018$ & $0.417 \pm 0.016$ \\
    \bottomrule
  \end{tabular}}
\end{table*}

\begin{table*}[h!]
  \centering
  \caption{TerraIncognita: No Adaptation}
  \resizebox{\textwidth}{!}{%
  \begin{tabular}{l cccc ccc}
    \toprule
    Target $\downarrow$ & L38 & L43 & L46 & L100 & Uniform Soup & TIES & TA \\
    \midrule
    L38  & -- & $0.454 \pm 0.004$ & $0.429 \pm 0.018$ & $0.563 \pm 0.016$ & $0.492 \pm 0.011$ & $0.518 \pm 0.009$ & $0.501 \pm 0.013$\\
    L43  & $0.192 \pm 0.006$ & -- & $0.612 \pm 0.007$ & $0.290 \pm 0.006$ & $0.425 \pm 0.011$ & $0.401 \pm 0.009$ & $0.439 \pm 0.008$\\
    L46  & $0.277 \pm 0.019$ & $0.552 \pm 0.008$ & -- & $0.386 \pm 0.014$ & $0.467 \pm 0.010$ & $0.463 \pm 0.011$ & $0.469 \pm 0.010$\\
    L100 & $0.622 \pm 0.033$ & $0.572 \pm 0.006$ & $0.440 \pm 0.055$ & -- & $0.627 \pm 0.018$ & $0.631 \pm 0.012$ & $0.651 \pm 0.015$\\
    \bottomrule
  \end{tabular}}
\end{table*}

\begin{table*}[h!]
  \centering
  \caption{Camelyon17: No Adaptation}
  \resizebox{\textwidth}{!}{%
  \begin{tabular}{l ccc ccc}
    \toprule
    Target $\downarrow$ & H0 & H3 & H4 & Uniform Soup & TIES & TA \\
    \midrule
    H1 & $0.864 \pm 0.014$ & $0.911 \pm 0.004$ & $0.857 \pm 0.014$ & $0.924 \pm 0.003$ & $0.890 \pm 0.006$ & $0.921 \pm 0.004$ \\
    H2 & $0.910 \pm 0.006$ & $0.825 \pm 0.068$ & $0.802 \pm 0.010$ & $0.870 \pm 0.007$ & $0.851 \pm 0.005$ & $0.880 \pm 0.008$ \\
    \bottomrule
  \end{tabular}}

\end{table*}

\begin{table*}[h!]
  \centering
  \caption{FMoW: No Adaptation}
  \resizebox{\textwidth}{!}{%
  \begin{tabular}{l ccccc ccc}
    \toprule
    Target $\downarrow$ & Africa & Americas & Asia & Europe & Oceania & Uniform Soup & TIES & TA \\
    \midrule
    Africa   & -- & $0.417 \pm 0.009$ & $0.428 \pm 0.011$ & $0.368 \pm 0.009$ & $0.280 \pm 0.007$ & $0.420 \pm 0.013$ & $0.394 \pm 0.010$ & $0.417 \pm 0.010$ \\
    Americas & $0.408 \pm 0.013$ & -- & $0.423 \pm 0.014$ & $0.402 \pm 0.010$ & $0.312 \pm 0.008$ & $0.450 \pm 0.014$ & $0.414 \pm 0.013$ & $0.446 \pm 0.012$ \\
    Asia     & $0.417 \pm 0.010$ & $0.414 \pm 0.010$ & -- & $0.374 \pm 0.009$ & $0.300 \pm 0.008$ & $0.430 \pm 0.010$ & $0.403 \pm 0.010$ & $0.431 \pm 0.011$ \\
    Europe   & $0.441 \pm 0.009$ & $0.500 \pm 0.008$ & $0.486 \pm 0.010$ & -- & $0.411 \pm 0.010$ & $0.537 \pm 0.013$ & $0.487 \pm 0.012$ & $0.537 \pm 0.012$ \\
    Oceania  & $0.383 \pm 0.011$ & $0.441 \pm 0.012$ & $0.400 \pm 0.013$ & $0.403 \pm 0.010$ & -- & $0.466 \pm 0.012$ & $0.435 \pm 0.013$ & $0.468 \pm 0.013$ \\
    \bottomrule
  \end{tabular}}
\end{table*}
\clearpage

\section{Linear Probing: Detailed Results}
\label{app:lp}

Here we provide results on linear probing with error bars (standard deviation) over three specialist finetuning runs for the datasets used in the main paper.

\begin{table*}[h!]
  \centering
  \caption{PASTIS: Linear Probing}
  \label{tab:pastis-seed-variance}
  \resizebox{\textwidth}{!}{%
  \begin{tabular}{l cccc cccc}
    \toprule
    & \multicolumn{7}{c}{Linear Probing} &  \\
    \cmidrule(lr){1-9}
    Target Tile $\downarrow$ & t30uxv & t31tfj & t31tfm & t32ulu & Uniform Soup & TIES & TA & Full FT on Target\\
    \midrule
    t30uxv & -- & $0.288 \pm 0.019$ & $0.303 \pm 0.005$ & $0.399 \pm 0.004$ & $0.415 \pm 0.015$ & $0.436 \pm 0.011$ & $0.442 \pm 0.013$ & $0.508 \pm 0.003$ \\
    t31tfj & $0.149 \pm 0.009$ & -- & $0.197 \pm 0.006$ & $0.199 \pm 0.005$ & $0.212 \pm 0.009$ & $0.211 \pm 0.010$ & $0.226 \pm 0.013$ & $0.343 \pm 0.007$ \\
    t31tfm & $0.315 \pm 0.012$ & $0.329 \pm 0.007$ & -- & $0.423 \pm 0.001$ & $0.426 \pm 0.012$ & $0.425 \pm 0.010$ & $0.428 \pm 0.015$ & $0.495 \pm 0.002$ \\
    t32ulu & $0.361 \pm 0.020$ & $0.422 \pm 0.041$ & $0.438 \pm 0.002$ & -- & $0.519 \pm 0.010$ & $0.517 \pm 0.009$ & $0.523 \pm 0.008$ & $0.572 \pm 0.002$ \\
    \bottomrule
  \end{tabular}}
\end{table*}

\begin{table*}[h!]
  \centering
  \caption{FTW: Linear Probing}
  \label{tab:ftw-seed-variance}
  \resizebox{\textwidth}{!}{%
  \begin{tabular}{l cccc cccc}
    \toprule
    & \multicolumn{7}{c}{Linear Probing} &  \\
    \cmidrule(lr){1-9}
    Target Country $\downarrow$ & DNK & LVA & HRV & EST & Uniform Soup & TIES & TA & Full FT on Target\\
    \midrule
    GER & $0.848 \pm 0.001$ & $0.841 \pm 0.001$ & $0.827 \pm 0.007$ & $0.843 \pm 0.001$ & $0.849 \pm 0.000$ & $0.846 \pm 0.001$ & $0.847 \pm 0.001$ & $0.822 \pm 0.000$ \\
    BEL & $0.744 \pm 0.003$ & $0.778 \pm 0.008$ & $0.675 \pm 0.001$ & $0.749 \pm 0.004$ & $0.763 \pm 0.004$ & $0.760 \pm 0.005$ & $0.764 \pm 0.002$ & $0.862 \pm 0.002$ \\
    NLD & $0.725 \pm 0.003$ & $0.713 \pm 0.001$ & $0.755 \pm 0.003$ & $0.729 \pm 0.007$ & $0.750 \pm 0.002$ & $0.735 \pm 0.004$ & $0.747 \pm 0.002$ & $0.800 \pm 0.001$ \\
    LTU & $0.768 \pm 0.001$ & $0.796 \pm 0.002$ & $0.690 \pm 0.008$ & $0.796 \pm 0.002$ & $0.789 \pm 0.003$ & $0.786 \pm 0.003$ & $0.788 \pm 0.004$ & $0.839 \pm 0.002$ \\
    \bottomrule
  \end{tabular}}
\end{table*}

\begin{table*}[htbp]
  \centering
  \caption{TerraIncognita: Linear Probing}
  \label{tab:terra-seed-variance}
  \resizebox{\textwidth}{!}{%
  \begin{tabular}{l cccc cccc}
    \toprule
    & \multicolumn{7}{c}{Linear Probing} &  \\
    \cmidrule(lr){1-9}
    Target Domain $\downarrow$ & L38 & L43 & L46 & L100 & Uniform Soup & TIES & TA & Full FT on Target\\
    \midrule
    L38  & -- & $0.853 \pm 0.005$ & $0.855 \pm 0.001$ & $0.847 \pm 0.008$ & $0.867 \pm 0.003$ & $0.872 \pm 0.004$ & $0.869 \pm 0.002$ & $0.969 \pm 0.010$ \\
    L43  & $0.807 \pm 0.003$ & -- & $0.809 \pm 0.004$ & $0.774 \pm 0.009$ & $0.813 \pm 0.003$ & $0.826 \pm 0.002$ & $0.813 \pm 0.003$ & $0.912 \pm 0.037$ \\
    L46  & $0.788 \pm 0.002$ & $0.787 \pm 0.008$ & -- & $0.743 \pm 0.008$ & $0.795 \pm 0.009$ & $0.799 \pm 0.006$ & $0.796 \pm 0.007$ & $0.922 \pm 0.028$ \\
    L100 & $0.906 \pm 0.006$ & $0.898 \pm 0.006$ & $0.904 \pm 0.010$ & -- & $0.901 \pm 0.006$ & $0.914 \pm 0.005$ & $0.900 \pm 0.003$ & $0.972 \pm 0.011$ \\
    \bottomrule
  \end{tabular}}
\end{table*}

\begin{table*}[htbp]
  \centering
  \caption{Camelyon17: Linear Probing}
  \label{tab:camelyon-seed-variance}
  \resizebox{\textwidth}{!}{%
  \begin{tabular}{l ccc ccc}
    \toprule
    & \multicolumn{5}{c}{Linear Probing} &  \\
    \cmidrule(lr){1-7}
    Target Hospital $\downarrow$ & H0 & H3 & H4 & Uniform Soup & TIES & TA \\
    \midrule
    H1 & $0.873 \pm 0.014$ & $0.848 \pm 0.004$ & $0.850 \pm 0.012$ & $0.873 \pm 0.003$ & $0.878 \pm 0.002$ & $0.889 \pm 0.004$ \\
    H2 & $0.904 \pm 0.006$ & $0.885 \pm 0.022$ & $0.884 \pm 0.010$ & $0.903 \pm 0.007$ & $0.893 \pm 0.005$ & $0.888 \pm 0.006$ \\
    \bottomrule
  \end{tabular}}
\end{table*}

\begin{table*}[htbp]
  \centering
  \caption{FMoW: Linear Probing}
  \label{tab:fmow-seed-variance}
  \resizebox{\textwidth}{!}{%
  \begin{tabular}{l ccccc cccc}
    \toprule
    & \multicolumn{7}{c}{Linear Probing} &  \\
    \cmidrule(lr){1-10}
    Target Continent $\downarrow$ & Africa & Americas & Asia & Europe & Oceania & Uniform Soup & TIES & TA & Full FT on Target\\
    \midrule
    Africa   & --     & $0.446 \pm 0.011$ & $0.279 \pm 0.015$ & $0.245 \pm 0.019$ & $0.323 \pm 0.017$ & $0.404 \pm 0.008$ & $0.433 \pm 0.009$ & $0.465 \pm 0.010$ & $0.440 \pm 0.005$ \\
    Americas & $0.431 \pm 0.015$ & --     & $0.272 \pm 0.013$ & $0.257 \pm 0.014$ & $0.342 \pm 0.018$ & $0.415 \pm 0.011$ & $0.427 \pm 0.012$ & $0.461 \pm 0.009$ & $0.444 \pm 0.004$ \\
    Asia     & $0.435 \pm 0.012$ & $0.442 \pm 0.013$ & --     & $0.248 \pm 0.017$ & $0.332 \pm 0.015$ & $0.469 \pm 0.010$ & $0.431 \pm 0.009$ & $0.468 \pm 0.007$ & $0.443 \pm 0.006$ \\
    Europe   & $0.521 \pm 0.016$ & $0.536 \pm 0.009$ & $0.379 \pm 0.016$ & --     & $0.461 \pm 0.011$ & $0.576 \pm 0.005$ & $0.447 \pm 0.004$ & $0.485 \pm 0.006$ & $0.548 \pm 0.003$ \\
    Oceania  & $0.401 \pm 0.020$& $0.436 \pm 0.015$ & $0.268 \pm 0.021$ & $0.242 \pm 0.022$ & --     & $0.418 \pm 0.013$ & $0.454 \pm 0.011$ & $0.490 \pm 0.009$ & $0.341 \pm 0.007$ \\
    \bottomrule
  \end{tabular}}
\end{table*}

\clearpage

\section{LoRA and Full Finetuning: Detailed Results}
\label{app:lora-full-ft}

Here we provide results on finetuning soups with LoRA and full finetuning, with error bars (standard deviation) over three specialist finetuning runs for the datasets used in the main paper.

\begin{table*}[htbp]
  \centering
  \caption{PASTIS: LoRA and Full Finetuning}
  \label{tab:pastis-lora-fullft-table}
  \resizebox{\textwidth}{!}{%
  \begin{tabular}{ll ccccc}
    \toprule
    Method & Target Tile & Pretrained & Best Specialist & Uniform Soup & TIES & TA \\
    \midrule
    \multirow{4}{*}{LoRA}
      & t30uxv & $0.515 \pm 0.005$ & $0.479 \pm 0.006$ & $0.525 \pm 0.009$ & $0.514 \pm 0.010$ & $0.510 \pm 0.007$ \\
      & t31tfj & $0.331 \pm 0.004$ & $0.329 \pm 0.003$ & $0.325 \pm 0.009$ & $0.318 \pm 0.011$ & $0.328 \pm 0.008$ \\
      & t31tfm & $0.500 \pm 0.004$ & $0.501 \pm 0.005$ & $0.514 \pm 0.005$ & $0.511 \pm 0.009$ & $0.512 \pm 0.012$ \\
      & t32ulu & $0.586 \pm 0.005$ & $0.569 \pm 0.004$ & $0.586 \pm 0.006$ & $0.582 \pm 0.006$ & $0.581 \pm 0.008$ \\
    \midrule
    \multirow{4}{*}{Full FT}
      & t30uxv & $0.508 \pm 0.003$ & $0.473 \pm 0.003$ & $0.536 \pm 0.040$ & $0.523 \pm 0.025$ & $0.527 \pm 0.033$ \\
      & t31tfj & $0.343 \pm 0.007$ & $0.338 \pm 0.008$ & $0.359 \pm 0.061$ & $0.334 \pm 0.063$ & $0.362 \pm 0.049$ \\
      & t31tfm & $0.495 \pm 0.002$ & $0.491 \pm 0.005$ & $0.515 \pm 0.029$ & $0.519 \pm 0.018$ & $0.514 \pm 0.023$ \\
      & t32ulu & $0.572 \pm 0.002$ & $0.560 \pm 0.013$ & $0.593 \pm 0.117$ & $0.596 \pm 0.086$ & $0.604 \pm 0.065$ \\
    \bottomrule
  \end{tabular}}
\end{table*}

\begin{table*}[htbp]
  \centering
  \caption{FTW: LoRA and Full Finetuning}
  \resizebox{\textwidth}{!}{%
  \begin{tabular}{ll ccccc}
    \toprule
    Method & Target & Pretrained & Best Specialist & Uniform Soup & TIES & TA \\
    \midrule
    \multirow{4}{*}{LoRA}
      & GER     & $0.810 \pm 0.004$ & $0.846 \pm 0.006$ & $0.843 \pm 0.002$ & $0.847 \pm 0.002$ & $0.845 \pm 0.001$ \\
      & BEL     & $0.745 \pm 0.006$ & $0.854 \pm 0.007$ & $0.853 \pm 0.000$ & $0.854 \pm 0.001$ & $0.856 \pm 0.000$ \\
      & LTU     & $0.759 \pm 0.008$ & $0.841 \pm 0.005$ & $0.845 \pm 0.002$ & $0.839 \pm 0.001$ & $0.841 \pm 0.002$ \\
      & NLD     & $0.747 \pm 0.001$ & $0.810 \pm 0.003$ & $0.814 \pm 0.002$ & $0.809 \pm 0.002$ & $0.814 \pm 0.001$ \\
    \midrule
    \multirow{4}{*}{Full FT}
      & GER     & $0.822 \pm 0.005$ & $0.840 \pm 0.009$ & $0.841 \pm 0.006$ & $0.844 \pm 0.004$ & $0.844 \pm 0.005$ \\
      & BEL     & $0.862 \pm 0.003$ & $0.862 \pm 0.001$ & $0.861 \pm 0.004$ & $0.864 \pm 0.005$ & $0.867 \pm 0.003$ \\
      & LTU     & $0.839 \pm 0.003$ & $0.842 \pm 0.001$ & $0.850 \pm 0.001$ & $0.848 \pm 0.001$ & $0.846 \pm 0.002$ \\
      & NLD     & $0.800 \pm 0.002$ & $0.816 \pm 0.001$ & $0.821 \pm 0.003$ & $0.823 \pm 0.004$ & $0.819 \pm 0.003$ \\
    \bottomrule
  \end{tabular}}
\end{table*}

\begin{table*}[htbp]
  \centering
  \caption{TerraIncognita: LoRA and Full Finetuning}
  \resizebox{\textwidth}{!}{%
  \begin{tabular}{ll ccccc}
    \toprule
    Method & Target & Pretrained & Best Specialist & Uniform Soup & TIES & TA \\
    \midrule
    \multirow{4}{*}{LoRA}
      & L38  & $0.933 \pm 0.004$ & $0.933 \pm 0.004$  & $0.938 \pm 0.005$ & $0.937 \pm 0.005$ & $0.934 \pm 0.004$ \\
      & L43  & $0.879 \pm 0.005$ & $0.886 \pm 0.005$  & $0.891 \pm 0.006$ & $0.893 \pm 0.006$ & $0.885 \pm 0.005$ \\
      & L46  & $0.881 \pm 0.005$ & $0.891 \pm 0.005$  & $0.885 \pm 0.006$ & $0.890 \pm 0.006$ & $0.885 \pm 0.005$ \\
      & L100 & $0.963 \pm 0.003$ & $0.955 \pm 0.004$  & $0.957 \pm 0.004$ & $0.961 \pm 0.004$ & $0.965 \pm 0.003$ \\
    \midrule
    \multirow{4}{*}{Full FT}
      & L38  & $0.980 \pm 0.010$ & $0.968 \pm 0.014$ & $0.973 \pm 0.024$ & $0.971 \pm 0.019$ & $0.971 \pm 0.021$ \\
      & L43  & $0.955 \pm 0.037$ & $0.910 \pm 0.045$ & $0.928 \pm 0.085$ & $0.937 \pm 0.065$ & $0.930 \pm 0.062$ \\
      & L46  & $0.955 \pm 0.028$ & $0.916 \pm 0.034$ & $0.927 \pm 0.065$ & $0.929 \pm 0.050$ & $0.924 \pm 0.055$ \\
      & L100 & $0.985 \pm 0.011$ & $0.972 \pm 0.014$ & $0.975 \pm 0.026$ & $0.982 \pm 0.020$ & $0.974 \pm 0.021$ \\
    \bottomrule
  \end{tabular}}
\end{table*}

\begin{table*}[htbp]
  \centering
  \caption{FMoW: LoRA and Full Finetuning}
  \resizebox{\textwidth}{!}{%
  \begin{tabular}{ll ccccc}
    \toprule
    Method & Target & Pretrained & Best Specialist & Uniform Soup & TIES & TA \\
    \midrule
    \multirow{5}{*}{LoRA}
      & Africa   & $0.455 \pm 0.006$ & $0.416 \pm 0.004$ & $0.454 \pm 0.012$ & $0.432 \pm 0.013$ & $0.441 \pm 0.010$ \\
      & Americas & $0.471 \pm 0.004$ & $0.464 \pm 0.005$ & $0.492 \pm 0.015$ & $0.494 \pm 0.015$ & $0.470 \pm 0.013$ \\
      & Asia     & $0.474 \pm 0.003$ & $0.443 \pm 0.003$ & $0.479 \pm 0.010$ & $0.459 \pm 0.009$ & $0.466 \pm 0.012$ \\
      & Europe   & $0.558 \pm 0.003$ & $0.559 \pm 0.002$ & $0.578 \pm 0.011$ & $0.560 \pm 0.012$ & $0.586 \pm 0.009$ \\
      & Oceania  & $0.317 \pm 0.008$ & $0.347 \pm 0.005$ & $0.397 \pm 0.018$ & $0.386 \pm 0.016$ & $0.380 \pm 0.019$ \\
    \midrule
    \multirow{5}{*}{Full FT}
      & Africa   & $0.440 \pm 0.006$ & $0.408 \pm 0.007$ & $0.488 \pm 0.022$ & $0.471 \pm 0.019$ & $0.469 \pm 0.023$ \\
      & Americas & $0.444 \pm 0.008$ & $0.426 \pm 0.006$ & $0.498 \pm 0.039$ & $0.448 \pm 0.030$ & $0.491 \pm 0.034$ \\
      & Asia     & $0.443 \pm 0.005$ & $0.429 \pm 0.005$ & $0.488 \pm 0.025$ & $0.477 \pm 0.021$ & $0.470 \pm 0.024$ \\
      & Europe   & $0.548 \pm 0.004$ & $0.550 \pm 0.003$ & $0.591 \pm 0.019$ & $0.554 \pm 0.017$ & $0.578 \pm 0.019$ \\
      & Oceania  & $0.341 \pm 0.011$ & $0.426 \pm 0.008$ & $0.494 \pm 0.042$ & $0.444 \pm 0.039$ & $0.483 \pm 0.038$ \\
    \bottomrule
  \end{tabular}}
\end{table*}

\clearpage

\section{Souping Based on Geographical Distances}
\label{app:geosoups}

So far in this work, we have considered soups that are produced by specialists chosen in an indiscriminate manner. However, when data is partitioned by geography, location co-ordinates and other metadata can potentially give us ways to identify the right subset of specialists to soup for a given target. 

As a first step toward using metadata to inform the production of model soups, we consider if and how geographical distance relates to the performance of specialists and their soups on a given target region. Past work offers two contentious perspectives in the context of souping. On one hand, the performance of source specialists might decay with geographic distance, since nearby regions share climate, crop types etc., suggesting that specialists from nearby regions could make better ingredients. However, diversity of training regions has also been found to improve generalization to unseen regions \citep{purohit2025doesspatialdistributionpretraining}, suggesting that using geographically diverse specialists may lead to more robust soups. 

\paragraph{Experiment.} From the FTW dataset, we select 8 countries as targets. For each target, we exclude the target and build 2 soups of 3 specialists each: a ``Near'' soup from the three specialists that are closest to the target, a ``Far'' soup from the three furthest. For each target, we also evaluate 3 instances of ``Random'' soups, where we randomly sample three source regions and evaluate their soup. We compare the performance and distances of the different groups, in two cases: no further adaptation and linear probing. As always, the target country is never included in the set of source countries.

\paragraph{Results.} In both cases, we observe no obvious correlations between geographic distances and optimal specialist selection for soups. The performance of any given soup is largely driven by the performance of the individual specialists, and we see no consistent trends that relate it to geographical distance from the target. For instance, the specialist for country SVN (Slovenia) is in the ``Near'' group for both targets AUT ($156$ km) and HRV ($118$ km), but performs very differently on the two target countries without further adaptation -- see the first two targets in \autoref{tab:design-a-zs}. Similarly, whether group ``Far'' outperforms group "Near" changes from target to target (\eg AUT vs SWE in \autoref{tab:design-a-zs}), and in most cases, one can randomly sample a set of source countries that outperform both groups. This holds true in the case of LP (\autoref{tab:design-a-lp}) as well. Still, we hesitate to rule out the existence of a correlation due to the presence of many confounding factors \eg differences in data quality and quantity across different countries, sampling biases within country-specific subsets etc.

We also see that while specialist performance is usually a good indicator of what the soup's performance will be without further adaptation, there are exceptions. For instance, on target HRV, the ``Near'' soup significantly outperforms its specialists while the ``Far'' soup does only as well as its worst specialist. While the magnitude of such differences shrinks in the linear probing regime, they continue to exist -- for instance, on target SVK, soups Random 2 and Random 3 have very similar performing specialists but with a modest difference in soup performance after LP. This further highlights the unpredictability of model merging and the benefits it confers.

\begin{table*}[htbp]
\centering
\caption{Geographical distances of various specialists to the target region and the performance of the soups they produce, without further adaptation. Distances are computed between country centroids.}
\label{tab:design-a-zs}
\footnotesize
\begin{tabular}{l l l l l c}
\toprule
Target & Group & Specialists & Dist.\ to target (km) & Specialist Transfer & Soup \\
\midrule
\multirow{5}{*}{AUT} & Near & SVN, HRV, SVK & 156, 273, 403 & 0.545, 0.524, 0.662 & 0.581 \\
 & Far & SWE, ESP, FIN & 1427, 1655, 1750 & 0.598, 0.590, 0.599 & 0.592 \\
 & Random 1 & NLD, SWE, ESP & 838, 1427, 1655 & 0.455, 0.598, 0.590 & 0.617 \\
 & Random 2 & FRA, LTU, LVA & 948, 1068, 1244 & 0.706, 0.659, 0.697 & 0.693 \\
 & Random 3 & HRV, GER, FRA & 273, 503, 948 & 0.524, 0.469, 0.706 & 0.542 \\
\midrule
\multirow{5}{*}{HRV} & Near & SVN, AUT, SVK & 118, 273, 524 & 0.169, 0.387, 0.390 & 0.583 \\
 & Far & EST, SWE, FIN & 1641, 1687, 1991 & 0.422, 0.226, 0.179 & 0.190 \\
 & Random 1 & SVN, SVK, LUX & 118, 524, 859 & 0.169, 0.390, 0.650 & 0.501 \\
 & Random 2 & DNK, SWE, FIN & 1304, 1687, 1991 & 0.196, 0.226, 0.179 & 0.222 \\
 & Random 3 & SVK, BEL, SWE & 524, 1000, 1687 & 0.390, 0.644, 0.226 & 0.481 \\
\midrule
\multirow{5}{*}{EST} & Near & LVA, FIN, LTU & 192, 372, 387 & 0.715, 0.813, 0.707 & 0.797 \\
 & Far & HRV, FRA, ESP & 1641, 2051, 2853 & 0.481, 0.605, 0.678 & 0.567 \\
 & Random 1 & FIN, GER, SVN & 372, 1240, 1538 & 0.813, 0.564, 0.548 & 0.682 \\
 & Random 2 & LVA, LUX, FRA & 192, 1560, 2051 & 0.715, 0.594, 0.605 & 0.727 \\
 & Random 3 & LTU, SWE, DNK & 387, 399, 962 & 0.707, 0.824, 0.747 & 0.804 \\
\midrule
\multirow{5}{*}{FIN} & Near & EST, SWE, LVA & 372, 431, 565 & 0.822, 0.861, 0.740 & 0.839 \\
 & Far & HRV, FRA, ESP & 1991, 2298, 3096 & 0.467, 0.455, 0.611 & 0.516 \\
 & Random 1 & GER, SVN, ESP & 1512, 1883, 3096 & 0.685, 0.530, 0.611 & 0.487 \\
 & Random 2 & SWE, GER, AUT & 431, 1512, 1750 & 0.861, 0.685, 0.445 & 0.588 \\
 & Random 3 & EST, LVA, LTU & 372, 565, 759 & 0.822, 0.740, 0.682 & 0.705 \\
\midrule
\multirow{5}{*}{LVA} & Near & EST, LTU, SWE & 192, 195, 500 & 0.833, 0.766, 0.751 & 0.812 \\
 & Far & BEL, FRA, ESP & 1495, 1934, 2733 & 0.753, 0.744, 0.616 & 0.738 \\
 & Random 1 & SVK, SVN, ESP & 970, 1363, 2733 & 0.724, 0.427, 0.616 & 0.567 \\
 & Random 2 & SWE, AUT, NLD & 500, 1244, 1348 & 0.751, 0.410, 0.408 & 0.527 \\
 & Random 3 & FIN, GER, LUX & 565, 1118, 1449 & 0.744, 0.500, 0.493 & 0.565 \\
\midrule
\multirow{5}{*}{SVK} & Near & AUT, SVN, HRV & 403, 451, 524 & 0.272, 0.408, 0.309 & 0.315 \\
 & Far & FRA, FIN, ESP & 1339, 1521, 2058 & 0.439, 0.736, 0.450 & 0.677 \\
 & Random 1 & AUT, SVN, EST & 403, 451, 1157 & 0.272, 0.408, 0.652 & 0.421 \\
 & Random 2 & AUT, LVA, SWE & 403, 970, 1276 & 0.272, 0.502, 0.778 & 0.549 \\
 & Random 3 & NLD, BEL, FRA & 1089, 1115, 1339 & 0.293, 0.417, 0.439 & 0.291 \\
\midrule
\multirow{5}{*}{SVN} & Near & HRV, AUT, SVK & 118, 156, 451 & 0.636, 0.735, 0.706 & 0.691 \\
 & Far & SWE, ESP, FIN & 1573, 1638, 1883 & 0.633, 0.674, 0.600 & 0.606 \\
 & Random 1 & HRV, EST, SWE & 118, 1538, 1573 & 0.636, 0.630, 0.633 & 0.686 \\
 & Random 2 & SVK, BEL, LTU & 451, 915, 1180 & 0.706, 0.650, 0.670 & 0.729 \\
 & Random 3 & SVK, LVA, EST & 451, 1363, 1538 & 0.706, 0.688, 0.630 & 0.694 \\
\midrule
\multirow{5}{*}{SWE} & Near & EST, FIN, LVA & 399, 431, 500 & 0.788, 0.824, 0.655 & 0.800 \\
 & Far & HRV, FRA, ESP & 1687, 1883, 2676 & 0.381, 0.590, 0.693 & 0.507 \\
 & Random 1 & LVA, DNK, ESP & 500, 686, 2676 & 0.655, 0.786, 0.693 & 0.777 \\
 & Random 2 & FIN, LTU, LUX & 431, 633, 1392 & 0.824, 0.641, 0.562 & 0.707 \\
 & Random 3 & LVA, GER, ESP & 500, 1119, 2676 & 0.655, 0.651, 0.693 & 0.558 \\
\bottomrule
\end{tabular}
\end{table*}

\begin{table*}[!htbp]
\centering
\caption{Geographical distances of various specialists to the target region and the performance of the soups they produce, when doing linear probing. Distances are computed between country centroids.}
\label{tab:design-a-lp}
\footnotesize
\begin{tabular}{l l l l l c}
\toprule
Target & Group & Specialists & Dist.\ to target (km) & Specialist+LP & Soup+LP \\
\midrule
\multirow{5}{*}{AUT} & Near & SVN, HRV, SVK & 156, 273, 403 & 0.646, 0.611, 0.706 & 0.679 \\
 & Far & SWE, ESP, FIN & 1427, 1655, 1750 & 0.693, 0.673, 0.705 & 0.704 \\
 & Random 1 & SVN, GER, ESP & 156, 503, 1655 & 0.647, 0.596, 0.672 & 0.643 \\
 & Random 2 & GER, BEL, SWE & 503, 806, 1427 & 0.596, 0.725, 0.696 & 0.690 \\
 & Random 3 & LTU, LVA, FIN & 1068, 1244, 1750 & 0.712, 0.706, 0.705 & 0.718 \\

\midrule
\multirow{5}{*}{HRV} & Near & SVN, AUT, SVK & 118, 273, 524 & 0.675, 0.703, 0.691 & 0.706 \\
 & Far & EST, SWE, FIN & 1641, 1687, 1991 & 0.653, 0.683, 0.694 & 0.693 \\
 & Random 1 & SVN, SVK, LUX & 118, 524, 859 & 0.675, 0.691, 0.691 & 0.703 \\
 & Random 2 & DNK, SWE, FIN & 1304, 1687, 1991 & 0.675, 0.684, 0.695 & 0.713 \\
 & Random 3 & SVK, BEL, SWE & 524, 1000, 1687 & 0.691, 0.732, 0.684 & 0.729 \\
\midrule
\multirow{5}{*}{EST} & Near & LVA, FIN, LTU & 192, 372, 387 & 0.813, 0.835, 0.829 & 0.840 \\
 & Far & HRV, FRA, ESP & 1641, 2051, 2853 & 0.663, 0.800, 0.739 & 0.749 \\
 & Random 1 & FIN, GER, SVN & 372, 1240, 1538 & 0.835, 0.673, 0.681 & 0.750 \\
 & Random 2 & LVA, LUX, FRA & 192, 1560, 2051 & 0.813, 0.681, 0.800 & 0.821 \\
 & Random 3 & LTU, SWE, DNK & 387, 399, 962 & 0.829, 0.844, 0.806 & 0.841 \\
\midrule
\multirow{5}{*}{FIN} & Near & EST, SWE, LVA & 372, 431, 565 & 0.863, 0.866, 0.854 & 0.873 \\
 & Far & HRV, FRA, ESP & 1991, 2298, 3096 & 0.688, 0.825, 0.789 & 0.791 \\
 & Random 1 & GER, SVN, ESP & 1512, 1883, 3096 & 0.753, 0.733, 0.789 & 0.762 \\
 & Random 2 & SWE, GER, AUT & 431, 1512, 1750 & 0.866, 0.753, 0.843 & 0.839 \\
 & Random 3 & EST, LVA, LTU & 372, 565, 759 & 0.863, 0.854, 0.833 & 0.862 \\
\midrule
\multirow{5}{*}{FRA} & Near & LUX, BEL, NLD & 494, 504, 694 & 0.652, 0.748, 0.656 & 0.711 \\
 & Far & LVA, EST, FIN & 1934, 2051, 2298 & 0.737, 0.722, 0.748 & 0.751 \\
 & Random 1 & DNK, SVK, FIN & 1224, 1339, 2298 & 0.720, 0.749, 0.748 & 0.750 \\
 & Random 2 & BEL, ESP, SVK & 504, 802, 1339 & 0.748, 0.718, 0.749 & 0.747 \\
 & Random 3 & LUX, DNK, SWE & 494, 1224, 1883 & 0.653, 0.720, 0.746 & 0.731 \\
\midrule
\multirow{5}{*}{GER} & Near & LUX, NLD, BEL & 341, 372, 426 & 0.694, 0.687, 0.778 & 0.743 \\
 & Far & EST, FIN, ESP & 1240, 1512, 1615 & 0.820, 0.828, 0.792 & 0.820 \\
 & Random 1 & DNK, SVN, HRV & 570, 650, 761 & 0.823, 0.770, 0.700 & 0.762 \\
 & Random 2 & SVN, LTU, LVA & 650, 998, 1118 & 0.770, 0.774, 0.800 & 0.796 \\
 & Random 3 & BEL, SWE, FIN & 426, 1119, 1512 & 0.777, 0.816, 0.828 & 0.824 \\
\midrule
\multirow{5}{*}{LVA} & Near & EST, LTU, SWE & 192, 195, 500 & 0.846, 0.851, 0.820 & 0.846 \\
 & Far & BEL, FRA, ESP & 1495, 1934, 2733 & 0.829, 0.814, 0.703 & 0.817 \\
 & Random 1 & SVK, SVN, LUX & 970, 1363, 1449 & 0.790, 0.685, 0.666 & 0.750 \\
 & Random 2 & EST, SWE, HRV & 192, 500, 1463 & 0.845, 0.820, 0.635 & 0.813 \\
 & Random 3 & SWE, SVK, BEL & 500, 970, 1495 & 0.820, 0.790, 0.830 & 0.824 \\

\midrule
\multirow{5}{*}{SVK} & Near & AUT, SVN, HRV & 403, 451, 524 & 0.810, 0.719, 0.660 & 0.783 \\
 & Far & FRA, FIN, ESP & 1339, 1521, 2058 & 0.793, 0.833, 0.767 & 0.846 \\
 & Random 1 & HRV, EST, SWE & 524, 1157, 1276 & 0.661, 0.816, 0.846 & 0.831 \\
 & Random 2 & SVN, LTU, BEL & 451, 777, 1115 & 0.720, 0.813, 0.801 & 0.815 \\
 & Random 3 & SVN, LVA, EST & 451, 970, 1157 & 0.720, 0.778, 0.816 & 0.829 \\

\midrule
\multirow{5}{*}{SVN} & Near & HRV, AUT, SVK & 118, 156, 451 & 0.570, 0.734, 0.684 & 0.654 \\
 & Far & SWE, ESP, FIN & 1573, 1638, 1883 & 0.654, 0.708, 0.644 & 0.654 \\
 & Random 1 & HRV, EST, SWE & 118, 1538, 1573 & 0.574, 0.630, 0.657 & 0.658 \\
 & Random 2 & SVK, BEL, LTU & 451, 915, 1180 & 0.684, 0.730, 0.664 & 0.713 \\
 & Random 3 & SVK, LVA, EST & 451, 1363, 1538 & 0.684, 0.672, 0.630 & 0.642 \\
\midrule
\multirow{5}{*}{ESP} & Near & FRA, BEL, LUX & 802, 1285, 1294 & 0.795, 0.783, 0.758 & 0.799 \\
 & Far & LVA, EST, FIN & 2733, 2853, 3096 & 0.773, 0.784, 0.790 & 0.793 \\
 & Random 1 & GER, SWE, LVA & 1615, 2676, 2733 & 0.738, 0.783, 0.773 & 0.787 \\
 & Random 2 & BEL, LVA, EST & 1285, 2733, 2853 & 0.783, 0.773, 0.784 & 0.796 \\
 & Random 3 & BEL, NLD, EST & 1285, 1469, 2853 & 0.783, 0.765, 0.784 & 0.806 \\
\midrule
\multirow{5}{*}{SWE} & Near & EST, FIN, LVA & 399, 431, 500 & 0.830, 0.840, 0.798 & 0.838 \\
 & Far & HRV, FRA, ESP & 1687, 1883, 2676 & 0.714, 0.798, 0.770 & 0.782 \\
 & Random 1 & EST, SVK, FRA & 399, 1276, 1883 & 0.831, 0.808, 0.798 & 0.831 \\
 & Random 2 & FIN, LTU, GER & 431, 633, 1119 & 0.840, 0.817, 0.711 & 0.813 \\
 & Random 3 & LVA, DNK, ESP & 500, 686, 2676 & 0.798, 0.800, 0.770 & 0.814 \\

\bottomrule
\end{tabular}
\end{table*}

\clearpage

\section{Weight Mixing Full Results}
\label{app:weight-mixing-detailed}

In this section, we provide per target results for weight mixing methods corresponding to Table 2 and Table 3. In addition to the mean difference in errors relative to the best strategy, we also show the mean ranking of a particular strategy across target partitions, and overall, across targets (\autoref{table:mixing-weights-tau1}). 

\begin{table*}[h!]
\centering
\caption{Detailed Weight Mixing Results. Mean Spec. refers to the mean over the performance of all specialists \ie the expected performance if a specialist was randomly picked. Spec.* refers to the best performance over all the considered specialists.}
\label{table:mixing-weights-tau1}

\renewcommand{\arraystretch}{0.8}
\setlength{\extrarowheight}{0pt}

\begin{tabular}{ll|cccc|ccccc}
\toprule
& & \multicolumn{4}{c|}{No Model Adaptation} & \multicolumn{4}{c}{Linear Probing} \\
\cmidrule(lr){3-6} \cmidrule(lr){7-10}
Dataset & Target & Uniform & Similarity & Entropy & Mean Spec. & Uniform & Similarity & Entropy & Spec.* \\
\midrule
\multirow{4}{*}{PASTIS}
  & t30uxv & 0.3104 & \textbf{0.3180} & 0.3127 & 0.2672 & \textbf{0.4152} & 0.3730 & 0.3572 & 0.3995 \\
  & t31tfj & 0.1286 & \textbf{0.1592} & 0.1193 & 0.1331 & 0.2124 & \textbf{0.2183} & 0.2003 & 0.1981 \\
  & t31tfm & 0.3002 & \textbf{0.3051} & 0.2878 & 0.2916 & 0.4255 & \textbf{0.4285} & 0.3880 & 0.4231 \\
  & t32ulu & 0.4192 & \textbf{0.4197} & 0.4179 & 0.3501 & \textbf{0.5189} & 0.4936 & 0.4969 & 0.4383 \\
\cmidrule(lr){2-10}
  & \textit{Mean Rank} & \textit{2.50} & \textbf{\textit{1.00}} & \textit{3.25} & \textit{3.25} & \textbf{\textit{1.50}} & \textit{2.00} & \textit{3.25} & \textit{3.25} \\
  & \textit{Mean Diff} & \textit{0.0109} & \textbf{\textit{0.0000}} & \textit{0.0161} & \textit{0.0400} & \textbf{\textit{0.0021}} & \textit{0.0170} & \textit{0.0348} & \textit{0.0306} \\
\midrule
\multirow{4}{*}{FTW}
  & GER     & 0.7360 & 0.8121 & \textbf{0.8166} & 0.7651 & \textbf{0.8487} & 0.8260 & 0.8290 & 0.8216 \\
  & BEL     & 0.6107 & \textbf{0.6693} & 0.5207 & 0.6274 & \textbf{0.7630} & 0.7360 & 0.6720 & 0.7382 \\
  & LTU   & 0.5158 & \textbf{0.5928} & 0.4369 & 0.5663 & \textbf{0.7885} & 0.7530 & 0.7440 & 0.7732 \\
  & NLD & 0.3314 & 0.3872 & \textbf{0.4644} & 0.3146 & \textbf{0.7503} & 0.6920 & 0.6960 & 0.7071 \\
\cmidrule(lr){2-10}
  & \textit{Mean Rank} & \textit{3.25} & \textbf{\textit{1.50}} & \textit{2.50} & \textit{2.75} & \textbf{\textit{1.00}} & \textit{3.25} & \textit{3.25} & \textit{2.50} \\
  & \textit{Mean Diff} & \textit{0.0873} & \textbf{\textit{0.0204}} & \textit{0.0761} & \textit{0.0674} & \textbf{\textit{0.0000}} & \textit{0.0359} & \textit{0.0524} & \textit{0.0276} \\
\midrule
\multirow{4}{*}{TerraIncognita}
  & L38  & 0.4929 & 0.5040 & \textbf{0.5392} & 0.4824 & \textbf{0.8671} & 0.8630 & \textbf{0.8671} & 0.8550 \\
  & L43  & 0.4308 & \textbf{0.6512} & \textbf{0.6512} & 0.3646 & 0.8134 & 0.8179 & \textbf{0.8184} & 0.8090 \\
  & L46  & 0.4590 & \textbf{0.5459} & 0.4985 & 0.4051 & 0.7950 & 0.7963 & \textbf{0.7999} & 0.7881 \\
  & L100 & 0.6299 & 0.5291 & \textbf{0.6795} & 0.5449 & 0.9008 & 0.9061 & \textbf{0.9074} & 0.9057 \\
\cmidrule(lr){2-10}
  & \textit{Mean Rank} & \textit{2.75} & \textit{2.12} & \textbf{\textit{1.38}} & \textit{3.75} & \textit{2.88} & \textit{2.25} & \textbf{\textit{1.12}} & \textit{3.75} \\
  & \textit{Mean Diff} & \textit{0.1008} & \textit{0.0464} & \textbf{\textit{0.0119}} & \textit{0.1547} & \textit{0.0041} & \textit{0.0024} & \textbf{\textit{0.0000}} & \textit{0.0088} \\
\midrule
\multirow{5}{*}{FMoW}
  & Asia     & 0.4299 & 0.4401 & \textbf{0.4469} & 0.3760 & \textbf{0.4759} & 0.4644 & 0.4741 & 0.4210 \\
  & Europe   & 0.5370 & 0.5199 & \textbf{0.5412} & 0.4595 & \textbf{0.4932} & 0.4682 & 0.4914 & 0.4483 \\
  & Africa   & 0.4197 & \textbf{0.4266} & 0.4099 & 0.3732 & \textbf{0.4715} & 0.4712 & 0.4503 & 0.4341 \\
  & Americas & 0.4496 & \textbf{0.4576} & 0.4368 & 0.3863 & \textbf{0.4677} & 0.4552 & 0.4460 & 0.4168 \\
  & Oceania  & 0.4657 & 0.4684 & \textbf{0.4749} & 0.4066 & \textbf{0.4878} & 0.4675 & 0.4758 & 0.4209 \\
\cmidrule(lr){2-10}
  & \textit{Mean Rank} & \textit{2.40} & \textbf{\textit{1.80}} & \textbf{\textit{1.80}} & \textit{4.00} & \textbf{\textit{1.00}} & \textit{2.60} & \textit{2.40} & \textit{4.00} \\
  & \textit{Mean Diff} & \textit{0.0091} & \textbf{\textit{0.0069}} & \textit{0.0075} & \textit{0.0691} & \textbf{\textit{0.0001}} & \textit{0.0139} & \textit{0.0116} & \textit{0.0509} \\
\midrule
\text{Overall} & \textit{Mean Rank} & \textit{2.71} & \textbf{\textit{1.62}} & \textit{2.21} & \textit{3.47} & \textbf{\textit{1.56}} & \textit{2.53} & \textit{2.50} & \textit{3.41} \\
 & \textit{Mean Diff} & \textit{0.0495} & \textbf{\textit{0.0178}} & \textit{0.0267} & \textit{0.0820} & \textbf{\textit{0.0015}} & \textit{0.0171} & \textit{0.0239} & \textit{0.0307} \\
\bottomrule
\end{tabular}
\end{table*}

% {
%     \small
%     \bibliographystyle{ieeenat_fullname}
%     \bibliography{main}
% }

\end{document}